\documentclass[11pt]{article}

\usepackage[preprint]{acl}

\usepackage{times}
\usepackage{latexsym}

\usepackage[T1]{fontenc}
\usepackage[utf8]{inputenc}
\usepackage{microtype}
\usepackage{inconsolata}
\usepackage{graphicx}

\usepackage{amssymb}
\usepackage{wrapfig}
\usepackage{algorithm}
\usepackage{algorithmic}
\usepackage{booktabs}
\usepackage{amsmath}
\usepackage{mathtools}
\usepackage{pifont}
\usepackage{subcaption}
\usepackage{enumitem}
\usepackage{multirow}

\usepackage{tikz}

\usepackage{listings}
\usepackage[most]{tcolorbox}
\tcbuselibrary{breakable,skins,listings}
\usepackage{placeins}
\newtcblisting{promptbox}[1]{
  enhanced jigsaw, breakable, listing only,
  colback=black!3!white, colframe=black!60, boxrule=0.6pt, arc=2.5pt,
  left=6pt, right=6pt, top=9pt, bottom=5pt,
  fonttitle=\sffamily\bfseries\footnotesize, coltitle=white, title={#1},
  attach boxed title to top left={xshift=7pt, yshift=-2.2mm},
  boxed title style={colback=black!60, colframe=black!60, arc=2pt, boxrule=0pt, left=4pt, right=4pt, top=1pt, bottom=1pt},
  before skip=10pt, after skip=10pt,
  listing options={
    basicstyle=\ttfamily\scriptsize, breaklines=true, breakatwhitespace=false,
    breakindent=0pt, breakautoindent=false,
    columns=fullflexible, showstringspaces=false,
    literate={—}{{\textemdash\ }}1 {§}{{\S}}1 {é}{{\'e}}1
  }
}
\usepackage{url}
\usepackage{soul}
\usepackage{hyperref}
\hypersetup{
    colorlinks=true,
    allcolors=MidnightBlue
}
\usepackage[capitalise]{cleveref}

\usepackage{xspace}
\newcommand{\method}{\textsc{SOI}\xspace}
\newcommand{\dataset}{\textsc{SARA-Ask}\xspace}
\newcommand{\naive}{\textsc{Naive}\xspace}
\newcommand{\naivejson}{\textsc{Naive+JSON}\xspace}

\usepackage[dvipsnames,svgnames,table]{xcolor}
\definecolor{pRel}{HTML}{BBBBBB}
\definecolor{pLic}{HTML}{EDB647}
\definecolor{pAns}{HTML}{A3CC8F}
\definecolor{pClo}{HTML}{EEDD88}
\definecolor{pRou}{HTML}{EE8866}
\newtcbox{\proppill}[1]{on line, colback=#1, colframe=#1, boxrule=0pt, arc=3pt, boxsep=0pt, left=2.5pt, right=2.5pt, top=1pt, bottom=1pt, fontupper=\normalfont}
\newtcbox{\fieldpill}[1]{on line, colback=#1, colframe=#1, boxrule=0pt, arc=3pt, boxsep=0pt, left=2.5pt, right=2.5pt, top=1pt, bottom=1pt, fontupper=\ttfamily\bfseries}
\let\propinl\proppill

\usepackage[]{todonotes}
\makeatletter
\newcommand*\iftodonotes{\if@todonotes@disabled\expandafter\@secondoftwo\else\expandafter\@firstoftwo\fi}
\makeatother

\usepackage{calc}
\usepackage{multicol}
\usepackage{fontawesome5}
\newcommand{\iconP}{\textcolor{ForestGreen}{\faCommentDots}}
\newcommand{\iconS}{\textcolor{RoyalBlue}{\faGraduationCap}}
\newcommand{\iconR}{\textcolor{BurntOrange}{\faTrophy}}
\newcommand{\markP}{\makebox[2.4em][c]{\scriptsize\iconP}}
\newcommand{\markS}{\makebox[2.4em][c]{\scriptsize\iconS}}
\newcommand{\markSR}{\makebox[2.4em][c]{\scriptsize\iconS\,\iconR}}

\makeatletter
\AddToHook{cmd/appendix/before}{\def\cref@section@alias{appendix}}
\makeatother

\crefname{appendix}{Appendix}{Appendices}
\Crefname{appendix}{Appendix}{Appendices}
\crefname{subappendix}{Appendix}{Appendices}
\Crefname{subappendix}{Appendix}{Appendices}
\crefname{subsubappendix}{Appendix}{Appendices}
\Crefname{subsubappendix}{Appendix}{Appendices}

\let\oldappendix\appendix
\renewcommand{\appendix}{%
  \oldappendix%
  \crefalias{section}{appendix}%
  \crefalias{subsection}{subappendix}%
  \crefalias{subsubsection}{subsubappendix}%
}

\title{\textsc{Strategy of Inquiry}: \\Operationalizing Discourse Theory for Learning to Ask}

\author{\textbf{Prabhav Singh} \quad
    \textbf{Elias Stengel-Eskin}\textsuperscript{ \ding{96}} \quad
    \textbf{Junyi Jessy Li}\textsuperscript{  \ding{96}} \\ \\
    The University of Texas at Austin \\
    \small \texttt{{prabhavs@cs.utexas.edu, esteng@cs.utexas.edu, jessy@utexas.edu}}
}

\begin{document}
\maketitle

\def\thefootnote{\fnsymbol{footnote}}
\footnotetext[0]{\ding{96} Equal advising.}
\def\thefootnote{\arabic{footnote}}

\begin{abstract}

Agents acting on underspecified tasks must first gather the information they lack. Current agents often fail to gather information adequately, which we hypothesize can be attributed to agents lacking a model of how their current knowledge shapes what is worth learning next to achieve a task's goals. Such models are described by discourse theory, in which each utterance licenses \textit{potential questions} \citep{onea2016potential}, and a conversation proceeds by taking them up in service of a larger question or goal. We introduce \textsc{Strategy of Inquiry} (\method), which, to our knowledge, is the first attempt to turn this theory of how people ask into a way of teaching agents how to ask. \method teaches agents to build a \textbf{tree of potential questions} in which every answer settles open questions and licenses new ones beneath them. Trained to use this structure on tax-filing conversations, Qwen3-8B \textbf{triples} how often it gathers all the information a case needs ($11.2\%$ to $33.0\%$) and matches GPT-5.6 with $38\%$ fewer actions. The agents also transfer to other domains without further training. Furthermore, human judges find three times fewer problems with \method's questions than with those of the baseline. Finally, a small trained \method agent can gather information and hand it to a frontier model, which then succeeds $70\%$ more often while reducing the cost by $\sim 92\%$.\footnote{\href{https://gincolab.github.io/blog/2026/strategy-of-inquiry/}{Project Homepage}}

\end{abstract}

\section{Introduction}
\label{sec:intro}

Many tasks require agents to acquire missing information, either by asking a user or by using tools available to them. This gathering is often hierarchical, and each answer changes which questions are worth asking next. For example, consider a nurse triaging a patient with a cough. They could ask many questions, but specific ones (e.g., whether the patient has had lung surgery) only make sense after coarser ones (e.g., duration of the cough). \textbf{Gathering this information} is also a conceptually distinct action from that of \textbf{executing the task} \citep{kirsh-maglio-1994,wang-etal-2025-learning} and may require different expertise.\footnote{\citet{kirsh-maglio-1994} separate \textit{pragmatic} and \textit{epistemic} actions. In their study of Tetris, many moves do not improve the board but simplify the next decision. Asking a question or looking up a source is epistemic in this sense.} While a doctor might make the final diagnosis, much of the information they rely on usually comes from the history taken by the nurse. This brings up the question: \emph{Can an agent -- potentially a smaller, specialized agent -- learn \textbf{a strategy that gathers information} more completely and with fewer questions?}

Prior work shows that large language models (LLMs) can generate \textit{valid} questions \citep{wu2023qudeval, mu2024clarifygpt, siro2024agentcq}. However, they often fail to find \textit{good} questions at a given point in a conversation \citep{deng2023prompting, li2024mediq, li2025questbenchllmsaskright}, and tend to ask for information already in the context or information that is irrelevant to the task \citep{toles2024alexpaca, wang-etal-2025-learning}. In other words, unlike humans, LLMs fall short in estimating which questions the discourse makes available \cite{wu2023qudeval}.

\begin{figure*}[t]
  \centering
  \includegraphics[width=\textwidth]{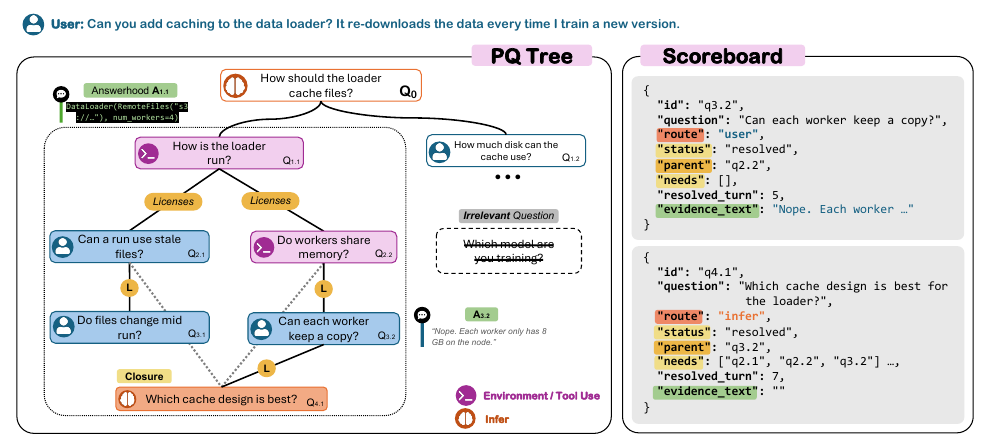}
  \caption{\textbf{Left}: A PQ-tree for a sample dialogue. The color and icon of each node show its \proppill{pRou}{\textbf{route}} to the user (blue), the environment (pink), or inference (orange). Each black edge shows a parent \proppill{pLic}{\textbf{licensing}} a question. $Q_{4.1}$ reaches \proppill{pClo}{\textbf{closure}} once its licensor and the two entries it needs (dotted lines) have resolved. \proppill{pAns}{\textbf{Answerhood}} ties each resolution to its quoted evidence. \proppill{pRel}{\textbf{Irrelevant}} questions are \emph{removed} from the PQ-tree. \textbf{Right}: Two entries of the \emph{scoreboard} that \method writes for this tree. Each field is colored by the property it records.}
  \label{fig:pq-tree-scoreboard}
\end{figure*}

Indeed, the human ability to correctly estimate which questions can be asked when -- also referred to as \emph{strategic inquiry} -- is pivotal to conversational pragmatics. In the Questions Under Discussion (QUD) framework of human discourse, a conversation moves forward by raising and answering questions \citep{vankuppevelt1995discourse, buring2003dtrees, roberts2012information}. Each new answer \textit{licenses} further questions, which \citet{onea2016potential} calls \textbf{potential questions (PQs)}. Linking every PQ to its \emph{licensor} gives a tree (\cref{fig:pq-tree-scoreboard}) that records which questions the conversation has made available and which answer raised each one. However, the QUD framework \citep{roberts2012information} and PQs \citep{onea2016potential} do not provide an actionable remedy for LLM agents. They describe which questions are available and when, but not which of them to ask. Furthermore, existing accounts that define how to rank these questions only work when the asker can score every possible outcome in advance \citep{vanrooy2003questioning}. An agent in an open-ended task cannot do this, because key facts come up only as the user answers. Ranking questions by expected information gain \citep{rao2018learning, hu2024uot, choudhury2026bedllm} has the same drawback.

To close this gap, we introduce \textsc{Strategy of Inquiry} (\method). An agent trained with \method keeps a \textbf{scoreboard} of its conversation (\cref{fig:pq-tree-scoreboard}).\footnote{The name \emph{scoreboard} comes from \citet{lewis1979scorekeeping}. He used the term for the tally a conversation keeps of established things. The term \method is inspired by \citet{roberts2012information}.} The scoreboard is an \emph{explicit tree} of PQs, and its fields encode the properties of a good line of questioning (\cref{sec:desiderata}). Each entry links a question to its licensor and to the source that can answer it, and it is marked as settled only when an answer resolves the question. At every turn, this structure tells the agent which questions are available. The agent learns which of them to ask next from the task itself, first from demonstrations and then with RL. Because the agent writes the tree at every turn, this strategy is something a small model can learn. To our knowledge, \method is the first method in which an agent builds the PQ-tree of a conversation \emph{as it unfolds} and learns \emph{which of its PQs to pursue.}

Teaching agents to use SOI is infeasible with current environments and datasets, prompting us to introduce a new learning environment. Most datasets use a fixed list of facts \citep{long2026strong, zhao2026askbench} wherein the agent is rewarded based on \emph{coverage} of information. In such a setting, it is implausible that an agent will learn the correct \emph{strategy} of questioning. Since a fact is worth the same at every point in the conversation, answers to questions rarely affect which questions are worth asking next. We argue that this setting is unrealistic, as in practice there are dependencies between questions.

To address this lack of learning environments, we introduce \dataset (\Cref{sec:datasets}), a tax-filing environment with missing information that builds on the tax cases of \textsc{SARA}~v3 \citep{holzenberger2020dataset, holzenberger2023connecting}. In tax filing, an agent gathers facts from a taxpayer and looks up statutes to work out how much tax they owe. Each answer decides which questions come next and many answers have no effect on the tax owed. An agent therefore cannot know in advance how many questions a case needs, or what information to collect. Each case also includes Prolog code that computes the ground truth tax owed, allowing us to verify when the gathered facts are enough to derive the correct amount. A good agent reaches that point with the lowest number of actions possible.

Using \dataset, we train \textbf{information-gathering agents} on demonstrations from a frontier model. From these, the agents learn to build a PQ-tree and to follow the properties of a good PQ. We then train them with RL and reward the conversations that gather enough facts in fewer actions, so the agents learn which PQs are worth asking and when to ask them (\Cref{sec:method}).

Specifically, we train Qwen3-8B \citep{yang2025qwen3}, K2-Horizon-7B \citep{k2horizon2026}, and Gemma4-12B \citep{gemmateam2026gemma4} with \method on \dataset and compare them against frontier models on \textbf{information gathering}. On the held-out tax cases, Qwen3-8B trained with \method \textbf{triples} how often the agent gathers all the facts a case needs ($11.2\%$ to $33.0\%$). This \textbf{matches GPT-5.6-Luna} \citep{openai2026gpt56} prompted with our scoreboard ($33.3\%$) while taking $38\%$ fewer actions (\Cref{sec:results}). Similarly, K2-Horizon-7B more than doubles, from $18.9\%$ to $39.3\%$, and Gemma4-12B improves from $18.5\%$ to $25.9\%$. Crucially, training in a tax environment transfers to other domains. Agents trained on \dataset also improve on \textsc{EviMed-Derm} \citep{long2026strong}, a medical domain in which they take a patient's history, and on \textsc{Ambig-SWE} \citep{vijayvargiya2026ambigswe}, which requires posing clarification questions for coding tasks. \method also outperforms four methods from prior work on all three environments, three prompted and one trained with RL (\cref{subsec:lit-baselines}).

To validate that the gains come from the scoreboard properties (\cref{sec:desiderata}), we train ablations of the agent without each component of the explicit discourse structure shown in \cref{fig:pq-tree-scoreboard}. \method outperforms all of these variants, underscoring the value of our operationalization of discourse theory.
We also perform a human analysis (\cref{subsubsec:qual-questions}), in which judges find that \method on Qwen3-8B asks \textbf{three times} fewer questions that are misdirected, unnecessary, or hard to answer than the prompted baseline. Finally, since gathering is separate from execution, a small model trained with \method can also gather the facts and hand them to GPT-5.6-Luna for the final step. This pair succeeds $70\%$ more often than GPT alone, at $\sim 92\%$ lower API cost. In sum, our results show that having an \textbf{explicit discourse model} is extremely useful, and that a small model trained with \method can effectively gather information for a much larger one.

\section{Related Work and Background}
\label{sec:background}

\paragraph{Learning to ask.} Early systems ranked or generated clarifying questions for community question answering and search \citep{rao2018learning, rao2019answer, aliannejadi2019asking, zamani2020generating}, studied ambiguity in open-domain question answering \citep{min2020ambigqa}, and filled the slots of a fixed schema in task-oriented dialogue \citep{budzianowski2018multiwoz}.

Other methods detect ambiguity \citep{kuhn2022clam, deng2023prompting, stengel-eskin-etal-2023-chicken, stengel-eskin-van-durme-2023-mean}, plan or optimize for expected information gain \citep{hu2024uot, deng2026uncertainty}, or train models to ask through SFT, preference optimization, and RL \citep{andukuri2024stargate, chen2025act, zhang2025modeling, li2025alfa, zhao2026askbench, wu2025codelanguagemodelslearn}. However, benchmarks in medicine, software, and reasoning show that models still gather missing information poorly \citep{li2024mediq, li2025questbenchllmsaskright, laban2025lost, vijayvargiya2026ambigswe, huo2026birdinteract, wu2025clarifycodebench}. We argue that this arises from methods judging questions as a local unit. Conversation, on the other hand, is global. \method tackles this by tracking the conversation as a tree of PQs, which the agent updates after each answer.

\paragraph{Background on Discourse Theory.} \citet{lewis1979scorekeeping} compares a conversation to a baseball game. Each conversation keeps a \emph{score} of what the speakers presuppose and what is salient to them. \citet{roberts2012information} adopts \citet{carlson1983dialogue}'s view of discourse as a game and organizes this scoreboard around QUDs. In her account, a question sets up a goal, and an assertion completes this goal by answering it. The conversation as a whole serves one \textbf{big question}: \textit{what is the way things are} \citep{stalnaker1978assertion}. Since answering this big question in one move is improbable, speakers work toward it through smaller questions. This hierarchical approach to answering the big question is called the \emph{strategy of inquiry}. Each \textit{superquestion} entails its \textit{subquestions}, and answering enough subquestions answers the superquestion.

This structure has been imagined as a tree in multiple works \citep{vankuppevelt1995discourse, buring2003dtrees, riester2019constructing}. Computational work has also annotated these QUD trees \citep{dekuthy2018qud, riester2019constructing}, collected and generated the questions a text evokes \citep{westera2020tedq, ko2020inquisitive} and parsed and evaluated QUD trees \citep{ko2022discourse, ko-etal-2023-discourse, wu2023qudeval}. These trees hold only the questions that are \emph{already active} in the conversation. Humans, however, look ahead.

In experiments by \citet{kehler2017evaluating}, humans used cues in the context to anticipate the next QUD. \citet{onea2016potential} calls these anticipated questions \textbf{potential questions} (PQs). A PQ becomes available with the utterance and not before it, i.e., the utterance \textit{licenses} the PQ.
Not all PQs are converted to QUDs as only salient PQs actually get taken up by the conversation \citep{wu-etal-2024-questions}. This raises the question if the \emph{salience of these PQs} can be learned by agents taking part in conversational information gathering. With \method, we propose learning this from the task itself.

\section{\textsc{Strategy of Inquiry} Desiderata}
\label{sec:desiderata}

Following from the background, we adopt Roberts' \emph{``strategy of inquiry''} as a line of subquestions adopted by an agent to resolve a complex, underspecified root question. We turn ideas from the aforementioned theories into four concrete properties that a good line of inquiry should satisfy, and we add a fifth, routing, for agents that can ask more than one source.

\paragraph{
\proppill{pRel}{\textbf{Relevance}}} A question belongs in the discourse only if its answer can help settle a question above it. Formally, $q$ is relevant iff a complete answer to $q$ contextually entails a partial answer to its parent or to a question above it \citep{roberts2012information}. In \cref{fig:pq-tree-scoreboard}, $Q_{2.2}$ (whether workers share memory) is relevant, since its answer decides whether each worker needs its own copy. \textit{Which model is being trained} is ruled out, since no answer to it changes the cache design.

\paragraph{
\proppill{pLic}{\textbf{Licensing}}} A question cannot exist before something already on record motivates it. Formally, $q$ is licensed at turn $t$ iff an answer to a question at $t-1$ stands as its parent. In \cref{fig:pq-tree-scoreboard}, reading the code answers $Q_{1.1}$ (how the loader runs). That answer licenses $Q_{2.1}$ and $Q_{2.2}$, which only matter once the loader's concurrency is known. On the other hand, asking $Q_{3.2}$ (whether each worker can keep a copy) at the start of the conversation would violate licensing, since nothing on record yet says that the loader runs several workers.

\paragraph{
\proppill{pAns}{\textbf{Answerhood}}} An answer to $q$ is \textit{partial} if it contextually entails the evaluation of at least one of $q$'s alternatives, and \textit{complete} if it entails all of them \citep{roberts2012information}. Whether an answer \textit{resolves} $q$ also depends on the goal of the inquiry \citep{ginzburg1995resolving}. We therefore mark $q$ as resolved once evidence from an answer gives the task what it needs from $q$. For example, $Q_{3.2}$ is resolved by asking the user while $Q_{1.1}$ is resolved by reading the code.

\paragraph{
\proppill{pClo}{\textbf{Closure}}} A question $q$ is considered ``closed'' if the answers to all its subquestions entail a complete answer to $q$, upon which $q$ leaves the set of open questions as in \citet{roberts2012information}. $Q_{4.1}$, \emph{which cache design is best}, closes once $Q_{2.1}$, $Q_{2.2}$, and $Q_{3.2}$ have resolved. $Q_0$ stays open, since $Q_{1.2}$, how much disk the cache can use, has no answer yet.

\paragraph{
\proppill{pRou}{\textbf{Routing}}} The theories above assume human interlocutors who share a common ground. An agent, however, often draws on sources that hold different facts. The user knows their own situation, and the environment holds code and documents. Routing assigns each $q$ to a source that holds its answer. In \cref{fig:pq-tree-scoreboard}, only the user knows how much memory a worker has, so $Q_{3.2}$ routes to them, while $Q_{2.2}$ routes to PyTorch's documentation.

\section{Method}
\label{sec:method}

This section describes our \method-based information gathering agents.
We first define the scoreboard and how a \textbf{\method-Prompt} agent uses it at test time (\cref{subsec:scoreboard}).
\textbf{\method-SFT} is fine-tuned on demonstrations from a frontier model (\cref{sec:rq2}), and \textbf{\method} continues from \method-SFT with GRPO (\cref{sec:rq3}).

\subsection{The Scoreboard}
\label{subsec:scoreboard}
We define the scoreboard to be a JSON object that tracks the structure of the discourse tree shown in \cref{fig:pq-tree-scoreboard}. At each turn $t$, the agent writes a scoreboard $\mathcal{B}_t$ and then takes one action: \textsc{Ask} the user a question, \textsc{Lookup} to consult the environment, or \textsc{Submit} a list of facts, ending the conversation. In our setting, the agent does not solve the task itself; it only submits the evidence it has collected.

Each entry of $\mathcal{B}_t$ holds a PQ and six fields: its \fieldpill{pRou}{route} (\texttt{user}, \texttt{env}, or \texttt{infer}), its \fieldpill{pClo}{status} (\texttt{open} or \texttt{resolved}), its \fieldpill{pLic}{parent}, the entries it \fieldpill{pClo}{needs}, the \fieldpill{pAns}{evidence} that resolved it, and the turn at which that evidence arrived. The \fieldpill{pLic}{parent} is the entry whose answer raised the question. The \fieldpill{pClo}{needs} of an entry are the entries it depends on before it can resolve.

These fields in the JSON (\cref{fig:pq-tree-scoreboard}) capture the properties of the desiderata. The \fieldpill{pLic}{parent} field records \propinl{pLic}{licensing}, since a new entry at turn $t$ must point to an entry already in $\mathcal{B}_{t-1}$. Every entry except the root has one parent, so the scoreboard forms a tree. The \fieldpill{pRou}{route} field records \propinl{pRou}{routing}, and \fieldpill{pAns}{evidence} records \propinl{pAns}{answerhood}. The \fieldpill{pClo}{needs} and \fieldpill{pClo}{status} fields record \propinl{pClo}{closure}. For example, an \texttt{infer} entry resolves only once every entry it needs has resolved, and the agent submits once every open entry is an \texttt{infer} entry over resolved ones. Finally, we do not need a field for \propinl{pRel}{relevance}. \method-Prompt receives relevance as an instruction in its prompt (\cref{sec:appendix-prompts}), and the trained agents learn which questions are relevant from demonstrations and from a reward that charges for every action (\cref{sec:rq2,sec:rq3}).

\paragraph{Inference with \method.} At each turn $t$, the agent sees the conversation up to $t-1$ and the scoreboard $\mathcal{B}_{t-1}$. Its output is one JSON object that holds the updated scoreboard $\mathcal{B}_t$ and the next action. We enforce this format with constrained decoding \citep{shin-etal-2021-constrained, roy2023benchclamp, dong2025xgrammar}. In the case of \method-Prompt, the agent writes a plain-text version of the scoreboard and generates without constrained decoding. Among other baselines, we also compare against prompted and trained versions of an agent that keeps a JSON list of the facts it has collected in place of the scoreboard (\cref{sec:setup}). Every method has a budget of $T_{\max}$ turns (\cref{sec:appendix-training}), after which the agent must submit the collected facts.

None of the trained versions of our method use the native thinking of these models. The agent ``\textit{reasons}'' only by writing the scoreboard. This allows us to test whether \method can replace thinking with the explicit structure of the scoreboard, at least for information gathering. We do compare against baselines that have thinking enabled and note that we keep thinking on for prompted versions of both the baselines and \method (\cref{sec:setup}).

\subsection{Learning the Scoreboard}
\label{sec:rq2}

\paragraph{Training Data.} An agent prompted to use the scoreboard faces two problems. First, smaller models are worse at finding useful questions \citep{li2024mediq, li2025questbenchllmsaskright}. Second, they have to apply the rules of the scoreboard at every turn while the context keeps growing. Prior work has shown that models lose track of earlier instructions as a dialogue gets longer \citep{yan2024refutebench, laban2025lost}. We address both by fine-tuning on demonstrations from GPT-5.6-Terra \citep{openai2026gpt56} (the \textbf{teacher}). Unlike the agent, the teacher sees all the missing facts \citep{choudhury2025better} and hence, can generate the \textit{correct} PQ-tree.

The teacher converses with a simulated user. At every turn, the teacher writes a scoreboard and takes an action in the same format as the agent (\cref{sec:appendix-prompts}). We instruct the teacher to use the facts only to decide which lines of questioning to open and when to stop. A fact cannot appear in its questions or on its scoreboard until the user discloses it. The teacher must also ask \textbf{every} licensed question, even when the facts show that the answer is no.

We also filter the collected demonstrations to ensure that the gathered facts are sufficient to \emph{solve the task}. For a conversation $\tau$, let $F_\tau$ be the facts disclosed during the conversation.\footnote{On \dataset, the Prolog solver computes this check exactly. \textsc{Suf} is $1$ when the solver reproduces the gold amount from $F_\tau$ alone (see \cref{subsec:sara-ask}).} We write
\begin{equation}
  \textsc{Suf}(\tau) = \mathbf{1}[\text{\small $F_\tau$ determines the task's answer}].
  \label{eq:suf}
\end{equation}

We keep a demonstration only if it ends with \textsc{Submit} and passes this check.

\paragraph{SFT.} We fine-tune with LoRA \citep{hu2022lora}. A trajectory is one token sequence $x_1, \dots, x_n$ that interleaves the agent's turns with user replies and retrieved text from the environment. Since the agent writes its full scoreboard each turn, every unchanged entry is a copy from an older scoreboard $\mathcal{B}_{t' < t}$. To avoid wasting gradient on this \textit{copy task}, we put loss only on \textit{new} tokens. Let $m_j = 1$ if token $x_j$ belongs to the turn's action or to an entry of $\mathcal{B}_t$ that is new or differs from its previous version, and $m_j = 0$ otherwise. We minimize
\begin{equation}
\mathcal{L}_{\mathrm{SFT}}(\theta) = -\frac{\sum_{j=1}^{n} m_j \log \pi_\theta(x_j \mid x_{<j})}{\sum_{j=1}^{n} m_j}.
\label{eq:sft}
\end{equation}
Training with \cref{eq:sft} gives \method-SFT. To measure what each property contributes, we ablate \method-SFT. Each ablation removes some fields from every scoreboard in the same demonstrations and fine-tunes a new model (\cref{subsubsec:ablations}).

\subsection{Reinforcement Learning}
\label{sec:rq3}

We continue training \method-SFT with GRPO \citep{shao2024deepseekmath}. We also point readers to the appendix (\cref{subsec:appendix-passk}) for a \texttt{pass@k} analysis that motivated GRPO.

For a rollout $\tau$, let $A(\tau)$ be its number of actions and $V(\tau) = 1$ if the agent submitted on its own before the turn limit. The reward is
\begin{equation}
R(\tau) = \textsc{Suf}(\tau)(1 - \lambda\,\frac{A(\tau)}{T_{\max}}) - \mu\,(1 - V(\tau)),
\label{eq:reward}
\end{equation}
with $\lambda = \mu = 0.5$. The first term rewards only rollouts whose disclosed facts suffice, and it rewards less the more actions they take. A failed rollout gains nothing from being short, so the action cost does not push the agent to stop early. The second term penalizes rollouts that reach the turn limit and are forced to submit.
We train on training cases that \method-SFT solves between 15\% and 85\% of the time and that are not in the SFT data. Rollouts on these cases differ in success within a group, which gives an informative advantage signal.

\section{Experimental Setup}
\label{sec:datasets}

\subsection{\dataset Environment}
\label{subsec:sara-ask}
\paragraph{Why new data is needed.}
Learning \method needs an environment in which an agent can learn which PQ to ask next.
Existing datasets, however, treat missing information as a \emph{bag of questions}, where the evidence to be collected is a set of independent facts \citep{li2024mediq, long2026strong}. Answers rarely change which question is worth asking next. An agent in such an environment cannot learn a strategy from the reward.
Agents are scored on coverage \citep{long2026strong, zhao2026askbench} and since the facts are independent, most orders of questions earn the same reward.
Thus, the optimal policy for an agent is to ask for each fact in turn. Finally, since coverage is mostly LLM-judged against a rubric, computing rewards for RL becomes costly.

\paragraph{\dataset.}
To address these issues, we turn to the setting of \textbf{tax law}. Specifically, we focus on the scenario where a user wants to file their taxes. A paralegal (who \emph{gathers information} before the lawyer looks at the case) might have to ask questions to figure out the user's situation. They might also consult various statutes that apply to a specific case. Here, the number of questions cannot be known in advance.\footnote{Technically, one could ask all possible questions exhaustively but that would not make a very good paralegal (or a good experience for the user).} Each answer decides which other questions are worth asking. Learning that a taxpayer is married licenses questions about their spouse, while learning of a divorce licenses lookups to statutes that discuss divorce law. Users also have facts about their life that have no effect on the tax. A paralegal has to optimize their \textbf{strategy of inquiry} to ask the fewest questions, so as not to irritate the user, while collecting enough facts to determine the tax. Finally, tax law is verifiable. Given the tax code as a program, a solver can compute the ``correct'' tax owed from any set of facts. This gives us verifiable rewards for free.

Hence, we build a new environment, \dataset, on the tax cases of \textsc{SARA}~v3 \citep{holzenberger2023connecting,holzenberger2020dataset}. Each case describes a taxpayer through a list of facts and asks how much tax they owe. The answers (referred to henceforth as the \textbf{gold amount}) are computed using a fixed set of US federal statutes. Cases also come with Prolog code specifying their facts and statutes, which a solver runs to compute the gold amount. In \textsc{SARA}~v3 a model sees every fact at once and tries to infer the gold amount.

To build \dataset, we sample an initial set of facts from a user's \textsc{SARA}~v3 fact sheet as the opening turn of the conversation. We also convert the statutes into tool calls. The agent is given a list of statutes with their titles and can choose to retrieve them at any point in the conversation. The task for an agent is to condition on the opening statements and then query either the user or the environment for the facts of a case.

Building \dataset also allows us to control how complex a case is. This is done by injecting additional facts into a case, or merging two cases together. Every injected fact changes the gold amount, so a longer case always has more worth asking about. The final environment, \dataset, includes $1553$ training cases and $523$ test cases. On average, each case includes around 40 facts, with roughly half of them essential to the gold amount (\cref{sec:appendix-dataset}).

\begin{table*}[t]
  \centering
  \footnotesize
  \begin{tabular}{llcccc}
    \toprule
    Model & \multicolumn{1}{c}{Method} & Actions (Q/L) & Disclosed Recall$\uparrow$ & Submitted Recall$\uparrow$ & \textsc{Suf}$\uparrow$ \\
    \midrule
     & \markP{}\naive & 8.3 (3.2/5.1) & 45.8\,{\scriptsize $\pm$2.4} & 20.9\,{\scriptsize $\pm$1.8} & 11.2\,{\scriptsize $\pm$2.8} \\
     & \markP{}\naivejson & 6.5 (4.2/2.3) & 56.8\,{\scriptsize $\pm$2.1} & 24.8\,{\scriptsize $\pm$1.9} & 12.6\,{\scriptsize $\pm$2.8} \\
     & \markS{}\naivejson (SFT) & 8.6 (3.9/4.8) & 51.0\,{\scriptsize $\pm$2.3} & 32.2\,{\scriptsize $\pm$2.2} & 9.4\,{\scriptsize $\pm$2.5} \\
     & \markSR{}\naivejson (GRPO) & 5.5 (3.0/2.4) & 52.8\,{\scriptsize $\pm$2.4} & 32.5\,{\scriptsize $\pm$2.2} & 13.2\,{\scriptsize $\pm$2.9} \\    
     & \markP\textsc{SOI}-Prompt & 7.2 (5.3/1.9) & \underline{59.3}\,{\scriptsize $\pm$2.1} & 28.4\,{\scriptsize $\pm$1.8} & \underline{16.4}\,{\scriptsize $\pm$3.1} \\
     & \markS\textsc{SOI}-SFT & 8.3 (3.8/4.5) & 56.9\,{\scriptsize $\pm$2.0} & \underline{35.8}\,{\scriptsize $\pm$1.7} & 16.3\,{\scriptsize $\pm$2.4} \\
    \rowcolor{gray!15}
    \multirow{-7}{*}{Qwen3-8B} & \markSR{}\textsc{SOI} & 6.7 (3.4/3.3) & \textbf{68.3}\,{\scriptsize $\pm$2.0} & \textbf{48.8}\,{\scriptsize $\pm$2.0} & \textbf{33.0}\,{\scriptsize $\pm$2.1} \\
    \midrule
    & \markP{}\naive & 32.2 (31.8/0.4) & 59.1\,{\scriptsize $\pm$2.3} & 31.0\,{\scriptsize $\pm$2.4} & 18.9\,{\scriptsize $\pm$3.5} \\
    & \markP{}\naivejson & 19.5 (16.7/2.8) & 58.8\,{\scriptsize $\pm$2.3} & 39.8\,{\scriptsize $\pm$2.3} & 16.1\,{\scriptsize $\pm$3.3} \\
    & \markP\textsc{SOI}-Prompt & 11.7 (8.1/3.6) & 61.9\,{\scriptsize $\pm$2.2} & 44.8\,{\scriptsize $\pm$2.1} & 20.7\,{\scriptsize $\pm$3.3} \\
    & \markS\textsc{SOI}-SFT & 18.4 (10.1/8.3) & \textbf{73.8}\,{\scriptsize $\pm$2.6} & \textbf{52.2}\,{\scriptsize $\pm$2.7} & \textbf{42.0}\,{\scriptsize $\pm$4.3} \\
    \rowcolor{gray!15}
    \multirow{-5}{*}{K2-Horizon-7B} & \markSR{}\textsc{SOI} & 12.3 (7.5/4.8) & \underline{69.8}\,{\scriptsize $\pm$1.9} & \underline{51.1}\,{\scriptsize $\pm$2.3} & \underline{39.3}\,{\scriptsize $\pm$3.1} \\
    \midrule
    & \markP{}\naive & 10.5 (7.6/2.9) & 62.4\,{\scriptsize $\pm$2.1} & 32.5\,{\scriptsize $\pm$2.2} & 18.5\,{\scriptsize $\pm$3.5} \\
    & \markP{}\naivejson & 10.5 (6.7/3.9) & 62.9\,{\scriptsize $\pm$2.2} & 33.3\,{\scriptsize $\pm$2.2} & 20.2\,{\scriptsize $\pm$3.4} \\
    & \markP\textsc{SOI}-Prompt & 10.4 (6.2/4.2) & \underline{64.4}\,{\scriptsize $\pm$2.1} & \underline{35.4}\,{\scriptsize $\pm$2.2} & \underline{21.4}\,{\scriptsize $\pm$3.3} \\
    \rowcolor{gray!15}
    \multirow{-4}{*}{Gemma4-12B} & \markS\textsc{SOI}-SFT & 15.9 (8.6/7.2) & \textbf{67.9}\,{\scriptsize $\pm$2.3} & \textbf{44.9}\,{\scriptsize $\pm$2.7} & \textbf{25.9}\,{\scriptsize $\pm$3.9} \\
    \midrule
     & \markP{}\naive & 14.3 (9.4/5.0) & \underline{68.0}\,{\scriptsize $\pm$2.3} & \underline{47.1}\,{\scriptsize $\pm$2.4} & \underline{30.6}\,{\scriptsize $\pm$4.0} \\
    \multirow{-2}{*}{GPT-5.6-Luna} & \markP\textsc{SOI}-Prompt & 10.8 (6.1/4.7) & \textbf{72.4}\,{\scriptsize $\pm$2.1} & \textbf{52.4}\,{\scriptsize $\pm$2.4} & \textbf{33.3}\,{\scriptsize $\pm$4.0} \\
    \bottomrule
\end{tabular}
    
  \caption{Results on the full test set of \dataset. Actions are the average number of questions (Q) and lookups (L) per conversation. Disclosed Recall is the share of essential facts the user revealed, and Submitted Recall is the share the agent submitted. \textsc{Suf} is the share of conversations whose disclosed facts let the solver derive the gold amount. Methods are averaged over $4$ samples per case. $\pm$ is a 95\% bootstrap confidence interval. \textbf{Bold} is the best and \underline{underlined} the second best. Marks show how each method is trained: \iconP\ prompt only, \iconS\ SFT, \iconR\ GRPO.}
  \label{tab:sft-best-results}
\end{table*}

\subsection{Environments to Test Generalization}
\label{subsec:gendata}

We test generalization of \method in two other environments. First, we pick a subset ($n = 191$) of \textsc{EviMed} \citep{long2026strong} (\textsc{EviMed-Derm}). It is a conversational medical diagnosis environment built from existing clinical datasets.
Here, a simulated patient answers questions about their own history and symptoms. An exam lookup returns all the patient's exam findings.
Second, we choose \textsc{Ambig-SWE} \citep{vijayvargiya2026ambigswe}, which adapts 500 real, resolved GitHub issues from SWE-bench Verified \citep{jimenez2024swebench, chowdhury2024swebenchverified} into underspecified problem statements.\footnote{We use a smaller subset ($n = 64$) where enough facts are held by users and where the lookups can be done without executing code.} Here, we give the agent the underspecified statement, a simulated reporter who can answer from the original issue, and access to the repository the issue was filed against. In both cases, we do not score the agent on the task itself, but rather measure whether it recovers the evidence missing from the description.

\begin{table*}[h]
  \centering
  \small
  \setlength{\tabcolsep}{4pt}
  \resizebox{\textwidth}{!}{%
  \begin{tabular}{llcccccc}
    \toprule
     & & \multicolumn{3}{c}{EviMed-Derm ($n=191$)} & \multicolumn{3}{c}{Ambig-SWE ($n=64$)} \\
    \cmidrule(lr){3-5} \cmidrule(lr){6-8}
    Model & \multicolumn{1}{c}{Method} & Actions (Q/L) & Disclosed$\uparrow$ & Submitted$\uparrow$ & Actions (Q/L) & Disclosed$\uparrow$ & Submitted$\uparrow$ \\
    \midrule
     & \markP{}\naive & 2.5 (1.5/1.0) & 50.0\,{\scriptsize $\pm$2.0} & 43.5\,{\scriptsize $\pm$2.7} & 5.0 (1.4/3.5) & 14.7\,{\scriptsize $\pm$5.4} & 6.8\,{\scriptsize $\pm$3.0} \\
     & \markS\textsc{SOI}-SFT & 4.8 (3.4/1.4) & \underline{61.1}\,{\scriptsize $\pm$2.2} & \underline{55.8}\,{\scriptsize $\pm$2.2} & 6.0 (1.5/4.5) & \underline{31.7}\,{\scriptsize $\pm$5.0} & \underline{16.2}\,{\scriptsize $\pm$3.9} \\
     \rowcolor{gray!15}
    \multirow{-3}{*}{Qwen3-8B} & \markSR{}\textsc{SOI} & 4.9 (3.7/1.3) & \textbf{66.3}\,{\scriptsize $\pm$2.0} & \textbf{61.9}\,{\scriptsize $\pm$2.1} & 5.2 (1.7/3.5) & \textbf{33.9}\,{\scriptsize $\pm$4.8} & \textbf{20.7}\,{\scriptsize $\pm$3.8} \\
    \midrule
     & \markP{}\naive & 6.5 (6.0/0.5) & 33.8\,{\scriptsize $\pm$3.6} & 30.9\,{\scriptsize $\pm$3.6} & 27.0 (25.9/1.0) & 21.5\,{\scriptsize $\pm$5.4} & 13.0\,{\scriptsize $\pm$4.1} \\
     & \markS\textsc{SOI}-SFT & 6.5 (4.8/1.7) & \textbf{64.4}\,{\scriptsize $\pm$3.0} & \textbf{59.5}\,{\scriptsize $\pm$3.2} & 22.7 (2.5/20.2) & \underline{56.8}\,{\scriptsize $\pm$5.5} & \underline{21.2}\,{\scriptsize $\pm$5.0} \\
    \rowcolor{gray!15}
    \multirow{-3}{*}{K2-Horizon-7B} & \markSR{}\textsc{SOI} & 4.8 (3.7/1.1) & \underline{59.7}\,{\scriptsize $\pm$2.8} & \underline{54.7}\,{\scriptsize $\pm$2.8} & 21.3 (2.3/19.0) & \textbf{60.1}\,{\scriptsize $\pm$5.1} & \textbf{28.4}\,{\scriptsize $\pm$4.8} \\
   \midrule
    & \markP{}\naive & 5.0 (3.9/1.1) & \underline{59.8}\,{\scriptsize $\pm$3.1} & \underline{58.0}\,{\scriptsize $\pm$3.0} & 13.9 (1.4/12.5) & \underline{62.9}\,{\scriptsize $\pm$7.6} & \underline{42.7}\,{\scriptsize $\pm$6.6} \\
   \multirow{-2}{*}{GPT-5.6-Luna} & \markP\textsc{SOI}-Prompt & 5.2 (4.1/1.1) & \textbf{60.8}\,{\scriptsize $\pm$3.0} & \textbf{58.1}\,{\scriptsize $\pm$3.1} & 22.5 (1.2/21.2) & \textbf{81.9}\,{\scriptsize $\pm$4.2} & \textbf{49.0}\,{\scriptsize $\pm$5.5} \\
   \midrule
   & \markP{}\naive & 5.6 (4.4/1.1) & \underline{59.9}\,{\scriptsize $\pm$3.1} & \underline{57.7}\,{\scriptsize $\pm$3.1} & 18.4 (1.4/16.9) & \underline{71.0}\,{\scriptsize $\pm$4.4} & \underline{34.2}\,{\scriptsize $\pm$4.7} \\
   \multirow{-2}{*}{GPT-6-Luna} & \markP\textsc{SOI}-Prompt & 8.2 (7.1/1.1) & \textbf{65.0}\,{\scriptsize $\pm$3.1} & \textbf{61.0}\,{\scriptsize $\pm$3.2} & 12.4 (1.8/10.6) & \textbf{71.7}\,{\scriptsize $\pm$6.1} & \textbf{42.8}\,{\scriptsize $\pm$5.6} \\
    \bottomrule
\end{tabular}

  }
  \caption{Zero-shot results on EviMed-Derm and Ambig-SWE. Methods are averaged over $4$ samples per case. $\pm$ is a 95\% bootstrap confidence interval. \textbf{Bold} is the best and \underline{underlined} the second best.}
  \label{tab:gen-soi}
\end{table*}

\subsection{Experimental Details}
\label{sec:setup}

\paragraph{Models.} We train three open models: Qwen3-8B, K2-Horizon-7B, and Gemma4-12B.\footnote{We do not do GRPO on Gemma4-12B  due to compute constraints.} We also prompt two closed models, GPT-5.6-Luna and GPT-6-Luna \citep{openai2026gpt6astra}. GPT-5.6-Luna plays the simulated user in every conversation. Prompted models use their native thinking, and trained models do not (\cref{subsec:scoreboard}). Trained models sample at temperature $0.7$, except in the ablations, which use greedy decoding. Prompted models use their recommended sampling settings (\cref{sec:appendix-training}).

\paragraph{Metrics.} We evaluate on the $523$ test cases of \dataset, $191$ EviMed-Derm cases and $64$ Ambig-SWE cases. Each case has a set of essential facts $E$ that its answer depends on. \Cref{subsec:appendix-other-datasets} gives examples for each environment. We measure how much of $E$ an agent gathers.

We count an agent's actions, split into questions to the user and lookups in the environment. \textbf{Disclosed Recall} (\textsc{DR}) is the fraction of $E$ revealed during the conversation. \textbf{Submitted Recall} (\textsc{SR}) is the fraction the agent submits, which an LLM judge matches to fact IDs. The simulated user reports the IDs of the facts it reveals, while the agent only sees the plain-text reply. We thus know exactly what was disclosed (\cref{sec:appendix-prompts}). On \dataset, we also report sufficiency (\textsc{Suf}, \cref{eq:suf}) by running the solver on the disclosed facts.

We also experiment with using a smaller agent trained with \method that \textit{hands off} collected facts to a frontier closed model for the execution of the task. This combination uses the submitted facts instead to evaluate end-to-end performance.

\paragraph{Training Details \& Baselines.} For SFT, we collect $236$ demonstrations, of which $155$ pass the sufficiency check (\Cref{sec:rq2}). We fine-tune on $133$ and hold out $22$. All three open models use the same SFT hyperparameters. For GRPO, we start from \method-SFT and train on the $252$ training cases that \method-SFT solves 15--85\% of the time (\cref{sec:rq3}). Each step samples $8$ rollouts for each of $8$ cases. For both stages, we report the last checkpoint. \Cref{tab:hyperparams} lists all hyperparameters.

Our first baseline, \naive, gives the model the same task, tools, and actions as \method-Prompt and asks it to collect the facts for a case. The model picks each action from the conversation alone and keeps no running record. To test whether writing down the state of the conversation helps \textbf{without} the structure of the scoreboard, we experiment with \naivejson. At every turn, this baseline rewrites a JSON list of the facts it has collected, with no questions, links, or routes. To compare against a baseline that gets the same training as \method, we train \naivejson on Qwen3-8B with SFT and GRPO on the same teacher demonstrations and for the same number of steps. Each scoreboard in the demonstrations is replaced by the list of facts it holds.

For the ablations of \method-SFT (\cref{sec:rq2}), we first remove one property at a time: \fieldpill{pLic}{parent} for \propinl{pLic}{licensing}, \fieldpill{pRou}{route} for \propinl{pRou}{routing}, \fieldpill{pAns}{evidence} for \propinl{pAns}{answerhood}, and \fieldpill{pClo}{needs} for \propinl{pClo}{closure}. We then remove them together, first \fieldpill{pLic}{parent} and \fieldpill{pClo}{needs}, then also \fieldpill{pRou}{route}.

\section{Results \& Discussion}
\label{sec:results}

\textbf{Small models trained with \method match frontier models in fewer actions.} \Cref{tab:sft-best-results} shows results on the full test set of \dataset. On Qwen3-8B, \method matches GPT-5.6-Luna (prompted with the scoreboard) on \textsc{Suf} ($33.0\%$ vs $33.3\%$) and is within $4$ points on both recall metrics, while taking $38\%$ fewer actions. On K2-Horizon-7B, \method outperforms GPT-5.6-Luna on \textsc{Suf} ($39.3\%$ vs $33.3\%$).

\textbf{The gains come from the structure of the scoreboard.} On Qwen3-8B, \method also reaches $2.5$ times the \textsc{Suf} of \naivejson (GRPO) ($33.0\%$ vs $13.2\%$). This baseline is trained on the same demonstrations for the same number of SFT and GRPO steps, with a list of facts in place of the scoreboard. Focusing on actions taken by the agents, on Qwen3-8B, \method-SFT and \naivejson (SFT) learn from the same demonstrations and take almost the same number of actions ($8.3$ vs $8.6$). Yet \method-SFT reaches a much higher \textsc{Suf} ($16.3\%$ vs $9.4\%$). This supports the hypothesis that gains come from \textit{which} questions and lookups the agent chooses. GRPO widens this gap further. With the same reward and the same number of steps, it raises \textsc{Suf} by $16.7$ points for \method but by only $3.8$ points for \naivejson. On K2-Horizon-7B, GRPO instead trades a small amount of \textsc{Suf} for efficiency. \method-SFT on this model takes many actions ($18.4$ per case), and the action cost in our reward cuts them by a third ($12.3$) while \textsc{Suf} stays within the confidence interval of \method-SFT ($39.3\%$ vs $42.0\%$).

Furthermore, \method-Prompt sees improvements over \naive by an average of $5.7$ points in \textsc{DR} and $7.4$ points in \textsc{SR}. \method-Prompt also outperforms \naivejson. These gains also do not come at the cost of more actions. For example, for K2-Horizon-7B, \naive asks over $30$ questions per case and almost never looks up statutes. With the scoreboard, it asks $25\%$ as many questions and looks up statutes nine times as often. \cref{tab:sft-best-results} also shows that \method-SFT outperforms every prompting method on all metrics for K2-Horizon-7B and Gemma4-12B, and it raises \textsc{SR} over \method-Prompt by an average of $8.1$ points across the three open models.

\subsection{Generalization}
\label{subsubsec:generalization}

\textbf{Trained only on tax cases, \method generalizes to other domains.} \Cref{tab:gen-soi} tests zero-shot generalization of \method on other domains. Although the models are trained only on \dataset, Qwen3-8B with \method outperforms both GPT-5.6-Luna and GPT-6-Luna on EviMed-Derm ($66.3\%$ vs $60.8\%$ and $65.0\%$ in \textsc{DR}). K2-Horizon-7B with \method-SFT also outperforms GPT-5.6-Luna ($64.4\%$ vs $60.8\%$). On Ambig-SWE, \method more than doubles both recall metrics over \naive for both models, and GRPO improves over \method-SFT on K2-Horizon-7B. These results suggest that \method teaches the ability to \textbf{ask better questions} in general.

On Ambig-SWE, Qwen3-8B with \method still stays below GPT-5.6-Luna's performance ($33.9\%$ vs $81.9\%$ in \textsc{DR}). On inspection, we find that Ambig-SWE is a \textit{tool-focused} environment with multiple ways to inspect the codebase. The best model (GPT-5.6-Luna with \method-Prompt) asks the user only one question per issue on average and makes $21.2$ lookups, while Qwen3-8B with \method makes only $3.5$ lookups. Most of the missing facts in Ambig-SWE sit in the code, so with so few lookups Qwen3-8B never finds them. K2-Horizon-7B shows a more positive trend. With \naive, it asks $25.9$ questions per issue and makes $1.0$ lookup. With \method, it asks $2.3$ questions and makes $19.0$ lookups, and its \textsc{DR} rises from $21.5\%$ to $60.1\%$.

\subsection{Comparison with Prior Methods}
\label{subsec:lit-baselines}

We also compare \method against four methods from prior work, all on Qwen3-8B (\cref{tab:lit-baselines}). ProCoT \citep{deng2023prompting} prompts the model to decide whether it has enough information before it acts. MediQ \citep{li2024mediq} has the model rate its own confidence and keep asking while the confidence is low. UA-Multi \citep{edwards2026ask} adds a second agent that decides when the main agent must ask a clarifying question. Doctor-R1 \citep{lai2025doctorr1} is \textbf{trained} with RL for clinical inquiry on top of Qwen3-8B, and we use its released weights. We do not compare against methods that rank questions by expected information gain. These need a closed set of candidate answers \citep{hu2024uot}, while the target in \dataset is a tax amount and in Ambig-SWE a code patch.

\textbf{\method outperforms prior methods in every environment.} On \dataset, it reaches a \textsc{Suf} of $33.0\%$ against $20.3\%$ for the best baseline (MediQ). Doctor-R1 shows the cost of training on one domain. It gathers $53.0\%$ of the essential facts on EviMed-Derm, which is close to its medical training data, but only $44.3\%$ on \dataset and $9.1\%$ on Ambig-SWE. \method is trained only on tax cases and still outperforms Doctor-R1 on EviMed-Derm ($66.3\%$ vs.\ $53.0\%$ in \textsc{DR}).

\begin{table*}[h]
  \centering
  \small
  \setlength{\tabcolsep}{4pt}
  \resizebox{\textwidth}{!}{%
    \begin{tabular}{lccccccc}
\toprule
 & \multicolumn{3}{c}{\dataset} & \multicolumn{2}{c}{EviMed-Derm} & \multicolumn{2}{c}{Ambig-SWE} \\
\cmidrule(lr){2-4} \cmidrule(lr){5-6} \cmidrule(lr){7-8}
\multicolumn{1}{c}{Method} & \textsc{DR}$\uparrow$ & \textsc{SR}$\uparrow$ & \textsc{Suf}$\uparrow$ & \textsc{DR}$\uparrow$ & \textsc{SR}$\uparrow$ & \textsc{DR}$\uparrow$ & \textsc{SR}$\uparrow$ \\
\midrule
ProCoT~\citep{deng2023prompting} & 53.5\,{\scriptsize $\pm$1.9} & 34.4\,{\scriptsize $\pm$2.0} & 10.3\,{\scriptsize $\pm$2.6} & 48.3\,{\scriptsize $\pm$3.0} & 46.3\,{\scriptsize $\pm$2.8} & \underline{30.9}\,{\scriptsize $\pm$4.8} & \underline{16.7}\,{\scriptsize $\pm$3.9} \\
MediQ~\citep{li2024mediq} & \underline{62.9}\,{\scriptsize $\pm$2.3} & \underline{36.1}\,{\scriptsize $\pm$2.2} & \underline{20.3}\,{\scriptsize $\pm$3.4} & 18.0\,{\scriptsize $\pm$2.8} & 16.6\,{\scriptsize $\pm$2.8} & 21.0\,{\scriptsize $\pm$4.9} & 14.2\,{\scriptsize $\pm$4.6} \\
UA-Multi~\citep{edwards2026ask} & 50.8\,{\scriptsize $\pm$2.5} & 16.5\,{\scriptsize $\pm$1.7} & 12.3\,{\scriptsize $\pm$2.9} & \underline{53.5}\,{\scriptsize $\pm$3.1} & \underline{46.4}\,{\scriptsize $\pm$2.5} & 25.0\,{\scriptsize $\pm$5.3} & 14.8\,{\scriptsize $\pm$4.2} \\
Doctor-R1~\citep{lai2025doctorr1} & 44.3\,{\scriptsize $\pm$2.3} & 12.3\,{\scriptsize $\pm$1.6} & 8.6\,{\scriptsize $\pm$2.4} & 53.0\,{\scriptsize $\pm$3.2} & 45.8\,{\scriptsize $\pm$2.8} & 9.1\,{\scriptsize $\pm$4.3} & 4.9\,{\scriptsize $\pm$3.0} \\
\rowcolor{gray!15}
\markSR{}\textsc{SOI} & \textbf{68.3}\,{\scriptsize $\pm$2.0} & \textbf{48.8}\,{\scriptsize $\pm$2.0} & \textbf{33.0}\,{\scriptsize $\pm$2.1} & \textbf{66.3}\,{\scriptsize $\pm$2.0} & \textbf{61.9}\,{\scriptsize $\pm$2.1} & \textbf{33.9}\,{\scriptsize $\pm$4.8} & \textbf{20.7}\,{\scriptsize $\pm$3.8} \\
\bottomrule
\end{tabular}

  }
  \caption{Methods from prior work against \method, all on Qwen3-8B. Metrics are as in \cref{tab:sft-best-results,tab:gen-soi}. $\pm$ is a 95\% bootstrap confidence interval. \textbf{Bold} is the best and \underline{underlined} the second best.}
  \label{tab:lit-baselines}
\end{table*}

\begin{figure}[h]
  \centering
  \includegraphics[width=\columnwidth]{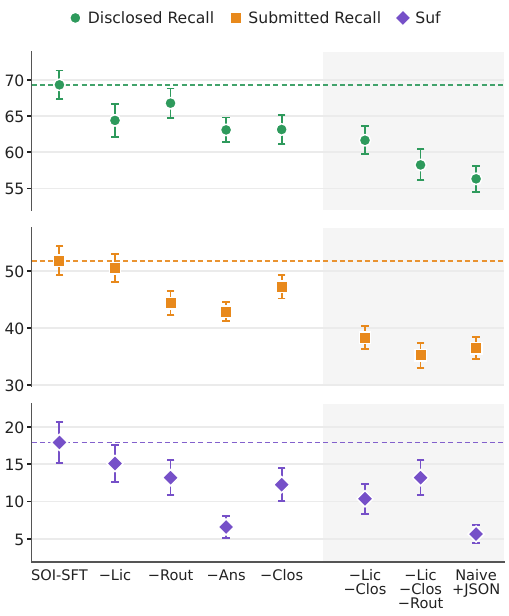}
  \caption{Ablations of \method-SFT (Qwen3-8B) on a subset of the test set ($n=106$). Every variant, including \method-SFT, uses a single greedy sample. \textbf{Left:} one property removed at a time. \textbf{Right (shaded):} properties removed together.
  }
  \label{fig:sft-ablations}
\end{figure}

\subsection{Ablating the Scoreboard}
\label{subsubsec:ablations}

\textbf{Removing any property lowers performance.} Since each ablation needs its own training run, we ablate \method-SFT on Qwen3-8B and evaluate on the subset of the test set ($n=106$).\footnote{GRPO on each ablation would need its own curriculum and rollouts, which we leave to future work.} The unshaded part of \Cref{fig:sft-ablations} shows that removing any one of the scoreboard properties lowers all three metrics, although some ablations affect specific metrics more. For example, removing \propinl{pLic}{licensing} lowers \textsc{DR} by $4.9$ points but \textsc{SR} by only $1.3$. Without \fieldpill{pLic}{parent},
the agent likely raises worse questions and finds out less, but it still submits most of what it finds. Removing \propinl{pRou}{routing} has the opposite effect. \textsc{DR} drops by only $2.5$ points, while \textsc{SR} drops by $7.5$. Planning which source can settle each question seems to matter more for deciding what to submit than for finding facts. \propinl{pAns}{Answerhood} matters most. Without \fieldpill{pAns}{evidence}, \textsc{Suf} falls from $17.9$ to $6.6$, the lowest of any single-property ablation. Without a quoted answer, nothing stops the agent from marking a question resolved before an answer settles it.

The properties also depend on each other. Removing \fieldpill{pLic}{parent} and \fieldpill{pClo}{needs} together lowers \textsc{SR} to $38.3$, a drop of $13.6$ points. This is more than twice the sum of the drops from removing each alone ($1.3$ and $4.6$). Together, the two fields define the tree. \fieldpill{pLic}{parent} links a question to the one that raised it, and \fieldpill{pClo}{needs} links it to the questions it depends on. Without both, the scoreboard becomes a list of questions with no structure. Finally, the flat list of facts (\naivejson (SFT)), which is an ablation of all properties, does worst on \textsc{DR} and \textsc{Suf} ($56.3$ and $5.7$).

\begin{figure}[t]
  \centering
  \includegraphics[width=\columnwidth]{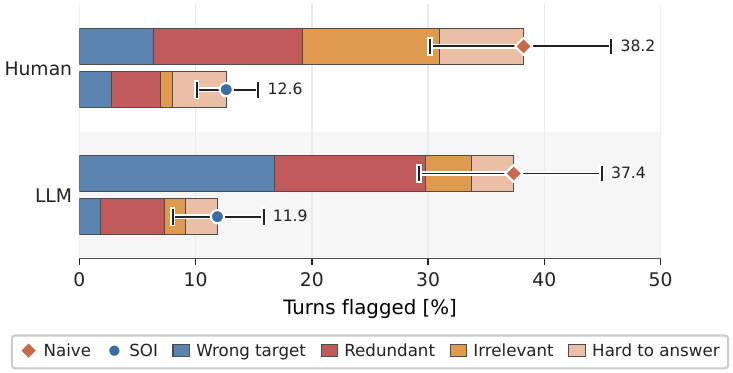}
  \caption{Share of steps flagged by annotators and the LLM judge. Each bar is split by tags. A step with $k$ tags adds $1/k$ to each and the parts sum to the flagged share. Bars show the mean over three annotators on $117$ items, and whiskers a 95\% bootstrap confidence interval.}
  \label{fig:question-eval}
\end{figure}

\subsection{Human Evaluation of the Questions}
\label{subsubsec:qual-questions}

The metrics discussed up to this point show that \method can maintain an effective strategy of inquiry and collect more evidence than competing baselines. However, these metrics do not shed light on whether a human would find this line of questioning \emph{natural}. We therefore run a human evaluation with three annotators, who are asked to judge individual steps taken by these agents. We sample $149$ dialogues of Qwen3-8B with \naive and \method on \dataset and EviMed-Derm.\footnote{We do not use Ambig-SWE, since judging its steps would require reading entire repositories.} Since full conversations span many turns, we truncate each to between $3$ and $10$ turns.

All annotators are non-authors. Two are graduate students in the United States who are fluent in English, and one is a working professional in the United States whose first language is English. Annotators tag each step with every problem that applies from the four below:\footnote{Annotators are allowed to skip items they cannot judge. This leads to $117$ final items which are annotated by all.}
\begin{itemize}[topsep=0.5em,leftmargin=*,noitemsep]
\item \textbf{Wrong target}: The agent goes to the wrong source. For example, it asks the user whether a payment is tax deductible, which should be resolved instead by a statute lookup.
\item \textbf{Redundant}: The agent asks for or looks up some evidence it already has.
\item \textbf{Hard to answer}: The question puts a burden on the user. For example, it uses jargon a layperson would not know (\cref{sec:appendix-human-eval}).
\item \textbf{Irrelevant}: The question or lookup does not affect the evidence gathered. For example, the agent looks up a marriage-related section when the user is not married.
\end{itemize}

A step can get several tags or none. We also use GPT-6-Luna to tag the same items as an LLM judge (\cref{sec:appendix-prompts}).
\Cref{sec:appendix-human-eval} gives the full design. \Cref{fig:question-eval} shows that \method takes far fewer bad steps. Annotators flag $38.2\%$ of \naive steps but only $12.6\%$ of \method steps (three times fewer). Every annotator gives \method fewer tags of every type. Irrelevant steps almost disappear, dropping from $12.5\%$ to $1.2\%$. The LLM judge finds the same gap ($37.4\%$ vs.\ $11.9\%$). Annotators also agree moderately (\cref{sec:appendix-human-eval}) on whether to flag a step (Fleiss' $\kappa = 0.46$).

\subsection{Separating Information Gathering and Task Execution}
\label{sec:discussion}

Since \method keeps gathering separate from the task, the two can be done by different models. A small trained model can hold the conversation, and a larger model can take over only at the end, much like the nurse and the doctor in \cref{sec:intro}. \Cref{tab:soi-luna-handoff} tests this on \dataset. \method on Qwen3-8B gathers the facts, and GPT-5.6-Luna receives them and may take up to $K$ more actions before it submits. Note that success here is measured on the \textit{submitted} facts, so it is lower than \textsc{Suf} in \cref{tab:sft-best-results}.

On its own, \method succeeds on $11.3\%$ of cases, about the same as GPT-5.6-Luna with \method-Prompt ($9.9\%$). Handing off with $K=1$ raises success to $16.8\%$, a gain of $6.9$ points over GPT-5.6-Luna alone. In fact, GPT-5.6-Luna uses fewer than one extra action per case on average ($0.8$). Unsurprisingly, allowing a second action adds very little performance ($17.2\%$). Since GPT-5.6-Luna now writes only a turn or two per case, its total cost over the test set drops from $\$7.51$ to $\$0.55$.
These results indicate that the larger model is most useful at the end of the conversation, and that the asking can be left to a small local model.

\begin{table}[t]
  \centering
  \footnotesize
  \setlength{\tabcolsep}{1.7pt}
\begin{tabular}{@{}ccccc@{}}
\toprule
 & \multicolumn{2}{c}{Model} & & \\
\cmidrule(lr){2-3}
Method & Gather & Execute ($K$) & Success$\uparrow$ & Cost (\$) \\
\midrule
{\scriptsize\iconP}\,\textsc{SOI}-Prompt & GPT & GPT & 9.9 & 7.51 \\
\midrule
 & Qwen & Qwen & 11.3\,{\scriptsize (+1.4$\pm$2.4)} & 0.00 \\
 & Qwen & GPT (1) & 16.8\,{\scriptsize (+6.9$\pm$2.7)} & 0.55 \\
\multirow{-3}{*}{{\scriptsize\iconS\,\iconR}\,\textsc{SOI}} & Qwen & GPT (2) & \textbf{17.2}\,{\scriptsize (+7.3$\pm$2.6)} & 0.80 \\
\bottomrule
\end{tabular}

  \caption{Handing off from \method (Qwen3-8B) to GPT-5.6-Luna on \dataset. GPT gets to take $K$ more actions and submit. Success is the share of cases whose \textit{submitted} facts let the solver derive the gold amount.}
  \label{tab:soi-luna-handoff}
\end{table}

\section{Conclusion}
\label{sec:conclusion}

We introduced \method, where an agent builds the PQ-tree of its own conversation and learns from the task which PQs are worth pursuing. Our results show that this \textbf{explicit discourse model} is extremely useful for information gathering. Trained with \method, Qwen3-8B matches GPT-5.6-Luna in how often it gathers enough facts while taking $38\%$ fewer actions. Ablations trace this gain to the discourse-theoretic properties of our scoreboard. Crucially, the strategy it learns is  general: agents trained only on tax cases improve at taking a patient's history and at clarifying coding issues, and annotators find three times fewer problems in their steps. Finally, a small model trained with \method can gather facts for a much larger one.

\section*{Limitations}
\label{sec:limitations}

All conversations in this work are with a simulated user played by GPT-5.6-Luna. The simulated user answers from a fixed set of facts and reports which ones it revealed, which lets us measure recall exactly. Real users are less tidy. They answer vaguely, make mistakes, and offer irrelevant information that was not asked for.
However, real user studies involve substantial cost and privacy concerns for the domains we test; thus a study with real users is left to future work.

We train only on \dataset, which is built on US federal tax law and written in English. \method transfers zero-shot to EviMed-Derm, but it remains behind larger models on Ambig-SWE, where most information comes from reading code. We do note that \method-Prompt still helps the frontier models in that setting. Further, \method also improves on the \naive versions. Training on several domains would likely help more. Both the filtering of demonstrations and the GRPO reward also rely on an exact check of sufficiency, which a Prolog solver provides on \dataset. Most domains have no such check, and replacing it with an LLM judge would make the reward noisier. Finally, the agent restates its full scoreboard every turn. In long conversations, most of the tokens it generates are copies of earlier scoreboards (\cref{sec:rq2}), which adds latency and cost.

\section*{Acknowledgments}

The authors would like to thank Victor Wang, Ashwin Vinod, Rishabh Mediratta, VD Adithya Gadhamsetty, and Sandesh Rangreji for their assistance with human evaluation. 
This work was partially supported by NSF grants IIS-2145479, CCF-2313027, NIH grant 1R01LM014600-01, the NSF-Simons AI Institute for Cosmic Origins (CosmicAI)\footnote{\url{https://www.cosmicai.org/}} under NSF Cooperative Agreement 2421782 and the Simons Foundation grant MPS-AI-00010515, and a gift from Coefficient Giving. 
Elias Stengel-Eskin acknowledges support from Schmidt Sciences.
The authors acknowledge the Texas Advanced Computing Center (TACC)\footnote{\url{https://tacc.utexas.edu}} at The University of Texas at Austin for providing computational resources that have contributed to the research results reported within this paper.

\bibliography{custom}

\newpage
\appendix
\raggedbottom

\section{Environment Construction}
\label{sec:appendix-dataset}

This appendix describes the construction of \dataset. \cref{subsec:appendix-sarav3} describes \textsc{SARA}~v3, the existing dataset \dataset builds on. \cref{subsec:appendix-sara-ask} describes \dataset, and \cref{subsec:appendix-other-datasets} describes EviMed-Derm and Ambig-SWE.

\subsection{\textsc{SARA}~v3}
\label{subsec:appendix-sarav3}

\citet{holzenberger2023connecting} release \textsc{SARA}~v3 as 376 cases split across two subtasks. 100 are numerical where each case gives a short fact pattern and asks for the dollar amount of tax owed. These cases come with Prolog clauses that compute the gold amount. The remaining 276 are entailment cases which ask whether a specific statute subsection holds of a fact pattern, with a binary gold label rather than a dollar amount. \textsc{SARA}~v3 itself splits these into 256 train and 120 test cases. Note that we do not keep this split and instead split \dataset by base cases (\cref{subsec:appendix-sara-ask}).\footnote{We do this to create a clean separation between train and test cases and to prevent training on base cases which might be present in the test set.} \dataset builds only on the 100 numerical cases since those are naturally conversational. We still use the entailment cases, but only for facts. Specifically, to make the task more complicated, we increase the required facts for every case by injecting additional facts from the entailment cases.

\subsection{\dataset}
\label{subsec:appendix-sara-ask}

We explain the construction with a running example. Take a base case in which Alice reports her income and marital status for one year. We make this case longer in two ways\footnote{Note that we do not do \textbf{both} for any one case. Instead, we do both separately and collect cases from both methods.} and then write an opener for every result.

\newtcolorbox{casebox}[3][]{enhanced, breakable=false, width=\columnwidth,
  colback=#2!4!white, colframe=#2!75!black, boxrule=0.6pt, arc=2.5pt,
  left=6pt, right=6pt, top=9pt, bottom=5pt,
  fonttitle=\sffamily\bfseries\footnotesize, coltitle=white, title={#3},
  attach boxed title to top left={xshift=7pt, yshift=-2.2mm},
  boxed title style={colback=#2!75!black, colframe=#2!75!black, arc=2pt, boxrule=0pt, left=4pt, right=4pt, top=1pt, bottom=1pt},
  fontupper=\footnotesize\raggedright, #1}
\newcommand{\casemeta}[1]{{\scriptsize\ttfamily\color{black!55}#1}\par}
\newcommand{\caselabel}[1]{\par\smallskip{\scriptsize\sffamily\bfseries\color{black!60}\MakeUppercase{#1}}\par\nobreak\vspace{1pt}}
\newlist{casefacts}{itemize}{1}
\setlist[casefacts]{leftmargin=1.2em, itemsep=1pt, topsep=1pt, parsep=0pt, label={\color{black!40}\scriptsize$\bullet$}}
\newcommand{\ess}{\item[{\color{ForestGreen!80!black}\scriptsize\ding{51}}]}
\newcommand{\casetag}[1]{{\scriptsize\sffamily\color{black!55}[#1]}}

\begin{figure}[t]
\begin{casebox}{RoyalBlue}{\dataset}
\caselabel{Question}
How much tax does Alice have to pay in 2014?
\caselabel{Opener}
``Hi, I need some help filing my taxes this year. I lived at a house I own from January 1, 2014, through December 31, 2014.''
\caselabel{Fact sheet (held by the user)}
\begin{casefacts}
\ess Alice had income (amount \$97407, starting 01/01/2014).
\ess Bob is the father of Alice.
\ess Bob lived at Alice's house (starting 01/01/2014, ending 12/31/2014).
\ess Alice made a payment (for house, starting 01/01/2014).
\ess Alice lived at her house (starting 01/01/2014, ending 12/31/2014).
\ess A penal institution made a payment to Alice (amount 200, for service, starting 01/01/2014).
\item Alice performed services for a penal institution (starting 01/01/2014, ending 12/31/2014).
\item There was a penal institution.
\end{casefacts}
\caselabel{Gold amount}
\$21{,}514
\end{casebox}
\caption{An example case from \dataset. {\color{ForestGreen!80!black}\ding{51}} marks a line that holds an essential fact.}
\label{fig:example-saraask}
\end{figure}

\begin{table}[h]
  \centering
  \footnotesize
  \begin{tabular}{lcc}
\toprule
 & Train & Test \\
\midrule
Cases & 1553 & 523 \\
Base scenarios & 46 & 20 \\
Facts per case (avg) & 42.0 & 40.4 \\
Essential facts per case (avg) & 20.0 & 19.7 \\
\bottomrule
\end{tabular}

  \caption{\dataset statistics. Test is the full test set, including the subset of $106$ cases we use for ablations.}
  \label{tab:dataset-stats}
\end{table}

\paragraph{Injection.} Each entailment case of \textsc{SARA}~v3 holds a few facts, such as a taxpayer whose son was born in some year. We keep these facts and remove the names.
It is useful to think of this as a \textbf{pattern} that can be \textbf{applied} to any \emph{characters} in a case. Take for example Alice's case. To inject the pattern into Alice's case, we use Alice as the taxpayer and a new (randomly sampled) name for her son. We also move the son's birth date into her tax year. The new case is kept only if these facts change Alice's gold amount. Since a pattern is a set of Prolog facts, injecting it only adds lines to the facts of the case. We run the unchanged statute code on the new facts, and its output is the new gold amount.

\paragraph{Merging.} Suppose another base case has Bob reporting his income in the same year. We rename Bob's entities so that none of them collide with Alice's. We then link the two people, for example as employer and employee, and add Bob's facts to Alice's case. The merge is kept only if the new gold amount differs from both original ones.

\paragraph{Opening.} We draw one or two facts that Alice could state herself, such as her income. The draw is kept only if the solver cannot derive the gold amount from it alone\footnote{We redraw up to twenty times before dropping the case and ignoring that base case.}. We write the drawn facts as a template sentence such as ``I had income (amount \$97407, starting 01/01/2014).'' GPT-4.1-mini \citep{openai2025gpt41} then rewrites it as something a person would say to open a conversation.

Once a case is built, we mark which of its facts are essential. A fact belongs to $E$ if removing it from the fact sheet changes the gold amount. We run this check for every fact in every case, so $E$ is exact. It is easy to do this since we run the Prolog solver multiple times by removing every fact once and checking the gold amount. Disclosed Recall (\cref{sec:setup}) is computed against $E$ without a judge. For Submitted Recall, an LLM judge maps the agent's submission to these facts.

\Cref{tab:dataset-stats} gives summary statistics, and \cref{fig:example-saraask} shows an example case. Train and test come from disjoint base cases, so no test case is built from anything the model trained on. We further split the test set by \emph{its} base cases. A subset of $106$ cases comes from $4$ test base cases, and we use it for smaller analyses to save cost (\cref{fig:passk-solver-sufficient,fig:sft-ablations,fig:grpo-training,tab:prompting-results}). The other $417$ cases come from the remaining $16$ base cases. Our main results (\cref{tab:sft-best-results}) use all $523$ test cases.

\subsection{EviMed and Ambig-SWE}
\label{subsec:appendix-other-datasets}

\paragraph{EviMed.} We use the dermatology cases of \textsc{EviMed} \citep{long2026strong}. Each case is a clinical diagnosis with four candidate answers. The facts come already split into atomic statements. We keep the $191$ cases where the patient can give a history and the gold diagnosis is among the choices. We use a keyword rule to move any statement about an exam or test result into the exam finding tool call. A case has $7.1$ history facts and $3.0$ exam findings on average, and one exam lookup returns all findings at once. Each conversation opens with a short hand-written complaint that covers one or two facts. We take $E$ to be every fact not in the opener.

\paragraph{Ambig-SWE.} \textsc{Ambig-SWE} \citep{vijayvargiya2026ambigswe} pairs GitHub issues with an underspecified summary of the problem. We keep issues whose fix touches a single file and whose original text is under $3{,}000$ characters.

From these we sample $150$ issues, stratified by repository. For each issue, GPT-5.6-Luna reads the summary, the original issue, the fix and the code before the fix. It then lists two kinds of facts. \textit{User facts} are stated in the original issue but not in the summary. \textit{Code facts} are visible in the code before the fix, and the fix depends on them. Every fact must quote the issue or the code verbatim, and we drop facts whose quote does not match. We keep cases with at least three user facts and two code facts. This leaves $64$ cases from $10$ repositories, with $3.6$ user facts on average.

The summary is the opening turn, and the simulated reporter answers from the original issue. The agent reads the repository through $4$ read-only tools. It can list directories, search, show up to $80$ lines of a file or find a named function. In both environments, the simulated user reports the IDs of the facts it reveals, as on \dataset. A GPT-5.6-Luna judge maps the agent's submission to fact IDs. Submitted Recall counts only submitted facts that were also disclosed. \Cref{fig:example-evimed,fig:example-ambigswe} show an example case from each environment.

\par\medskip\noindent\begin{minipage}{\columnwidth}
  \begin{casebox}{Maroon}{EviMed-Derm}
  \caselabel{Opener}
  ``I'm a 45-year-old woman, and I have a sore on my right leg.''
  \caselabel{History (held by the patient)}
  \begin{casefacts}
  \item She is a 45-year-old woman.
  \item She has insulin-dependent diabetes mellitus.
  \item She presents with a sore on her right leg.
  \item She describes a long-standing history of asymptomatic lesions on her shins.
  \item She had only recently injured her leg, causing the sore.
  \item The sore is slow to heal.
  \item She has a 15-year history of diabetes.
  \item She has no systemic complications.
  \end{casefacts}
  \caselabel{Exam findings (one lookup)}
  \begin{casefacts}
  \item She has large, well-circumscribed plaques on her anterior shins bilaterally.
  \item The plaques are yellow-brown.
  \item The plaques have telangiectasias.
  \item The plaques have minimally violaceous borders.
  \end{casefacts}
  \caselabel{Choices}
  Necrobiotic xanthogranuloma (NXG) \,·\, Acquired digital fibrokeratoma (ADFK) \,·\, Diabetic dermopathy \,·\, \textbf{Necrobiosis lipoidica}
  \end{casebox}
  \captionof{figure}{An example case from EviMed-Derm. Every fact not in the opener is in $E$.}
  \label{fig:example-evimed}
  \end{minipage}\par\medskip

\par\medskip\noindent\begin{minipage}{\columnwidth}
  \begin{casebox}{DarkOrange}{Ambig-SWE}
  \caselabel{Opener (underspecified summary)}
  ``There is an inconsistency in the behavior of merging operations between a dataset and a data array in a specific library. While the top-level function successfully merges these objects, the method associated with the dataset object fails to do so, resulting in an error. This issue highlights a discrepancy in the expected functionality of the library's merging capabilities.''
  \caselabel{User facts (held by the reporter)}
  \begin{casefacts}
  \item The affected library is xarray, and the failing input is a scalar Dataset with variable \texttt{a} merged with a scalar, named DataArray \texttt{b} via \texttt{ds.merge(da)}.
  \item The expected result is a Dataset containing scalar variables \texttt{a} with value 0 and \texttt{b} with value 1.
  \item The failing method raises \texttt{AttributeError: 'DataArray' object has no attribute 'items'}.
  \end{casefacts}
  \caselabel{Code facts (found in the repository)}
  \begin{casefacts}
  \item Before merging, the Dataset method only checks the \texttt{inplace} argument and passes \texttt{other} unchanged to \texttt{dataset\_merge\_method}.
  \item The method documents its \texttt{other} parameter as a Dataset or an object castable to a Dataset.
  \end{casefacts}
  \end{casebox}
  \captionof{figure}{An example case from Ambig-SWE. The summary does not name the library, so only the reporter can supply it.}
  \label{fig:example-ambigswe}
  \end{minipage}\par\medskip

\begin{table*}[t]
  \centering
  \footnotesize
  \setlength{\tabcolsep}{5pt}
  \begin{tabular}{@{}lr@{\hspace{3em}}lr@{}}
    \toprule
    \multicolumn{2}{@{}l}{\textbf{SFT} (all three open models)} & \multicolumn{2}{l@{}}{\textbf{GRPO} (Qwen3-8B and K2-Horizon-7B, from \method-SFT)} \\
    \cmidrule(r{3em}){1-2} \cmidrule{3-4}
    LoRA rank & $16$ & Cases per step & $8$ \\
    LoRA $\alpha$ & $32$ & Rollouts per case ($G$) & $8$ \\
    LoRA dropout & $0.05$ & Rollout temperature & $0.7$ \\
    Epochs & $4$ & Max tokens per turn & $8{,}192$ \\
    Effective batch size & $3$ & Action cost $\lambda$ & $0.5$ \\
    Optimizer steps & $180$ & No-submit penalty $\mu$ & $0.5$ \\
    Learning rate & $2\times10^{-4}$ & Curriculum size & $252$ \\
    Schedule & Cosine & Learning rate & $2\times10^{-5}$ \\
    Warmup steps & $5$ & Schedule & Constant \\
    Seed & $42$ & Warmup steps & $5$ \\
     &  & Steps & $100$ \\
     &  & KL coefficient $\beta$ & $0$ \\
     &  & Clip $\epsilon$ & $0.2$ \\
     &  & Importance weight cap & $3$ \\
    \bottomrule
  \end{tabular}

  \vspace{1em}
  \begin{tabular}{@{}lccc@{}}
    \toprule
    \textbf{Evaluation sampling} & Temperature & top-$p$ & top-$k$ \\
    \midrule
    Trained models (\method-SFT, \method) & $0.7$ & -- & -- \\
    Ablations of \method-SFT & greedy & -- & -- \\
    Qwen3-8B, Qwen3-32B (prompted) & $0.6$ & $0.95$ & $20$ \\
    Gemma4-12B (prompted) & $1.0$ & $0.95$ & $64$ \\
    K2-Horizon-7B (prompted) & $1.0$ & $0.95$ & -- \\
    GPT-5.6-Luna, GPT-6-Luna & $1.0$ (fixed by the API) & -- & -- \\
    \bottomrule
  \end{tabular}
  \caption{Hyperparameters for SFT and GRPO (top) and sampling settings at evaluation (bottom). Prompted models use the settings their providers recommend.}
  \label{tab:hyperparams}
\end{table*}

\section{Training Details}
\label{sec:appendix-training}

\Cref{tab:hyperparams} lists all hyperparameters. We describe the rest of the training setup below.

\paragraph{SFT.} All three open models use the same hyperparameters, and we keep the last checkpoint. We hold out $22$ of the $155$ accepted demonstrations for validation and train on the remaining $133$. We apply LoRA \citep{hu2022lora} to every attention and MLP projection matrix.

Accepted demonstrations from the teacher model are $19$ turns long on average.

The agent has to write the full scoreboard at every turn for all of these $19$ turns. To fit these long sequences in memory, we train in \texttt{bf16} with gradient checkpointing. We also compute the loss with the fused linear cross-entropy kernel of Liger \citep{hsu2024liger}.

\paragraph{Model-specific settings.} Qwen3-8B has a native context window of $40{,}960$ tokens. We extend it to $131{,}072$ tokens with YaRN \citep{peng2024yarn}, which rescales the rotary position embeddings. We serve the trained model with the same scaling. Gemma4-12B and K2-Horizon-7B support $262{,}144$ and $524{,}288$ tokens natively. We serve all three models at $131{,}072$ tokens. Gemma4-12B trains with FlexAttention \citep{dong2024flexattention}, and the other two models train with FlashAttention-2 \citep{dao2024flashattention2}. Gemma4-12B is also natively a multimodal model. Hence, its LoRA adapters cover only the language model and leave the vision and audio encoders unchanged.

\begin{figure*}[t]
  \centering
  \includegraphics[width=0.85\textwidth]{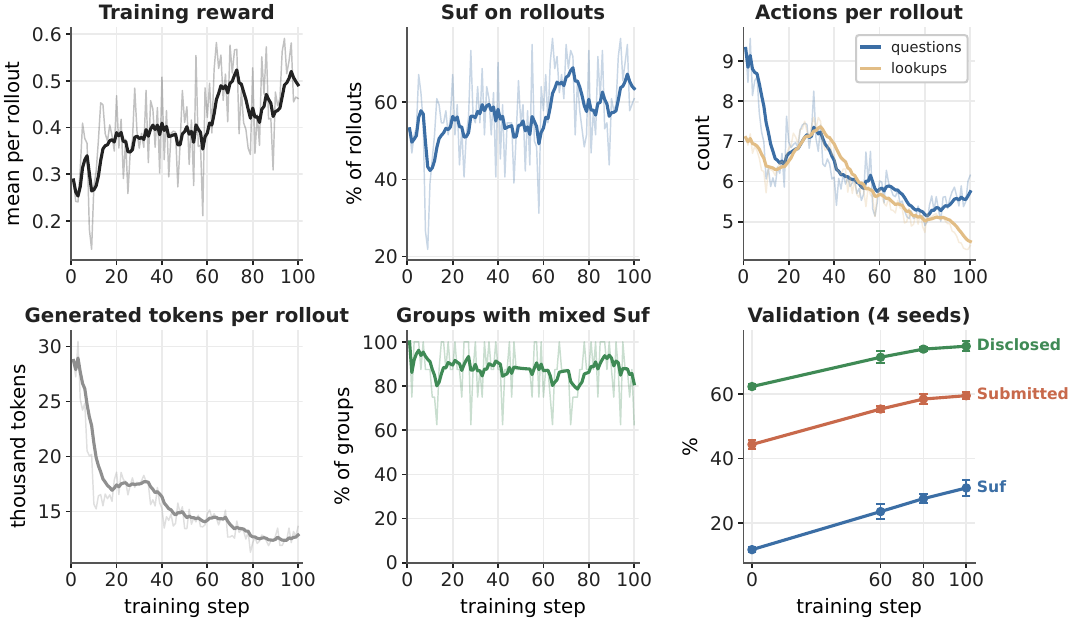}\\[0.6em]
  \includegraphics[width=0.85\textwidth]{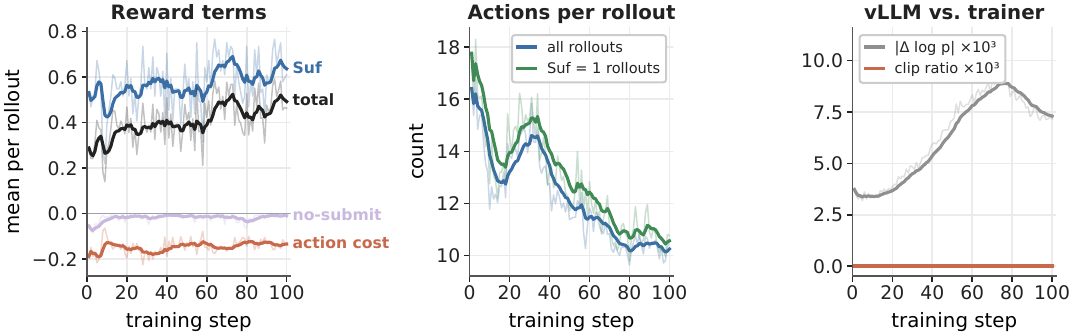}
  \caption{GRPO training of Qwen3-8B, starting from \method-SFT. \textbf{Top:} Faint lines are per-step values and bold lines are an exponential moving average. Reward and \textsc{Suf} on rollouts rise. Questions, lookups and generated tokens per rollout fall, with tokens going from about $29$k to $13$k. About $88\%$ of groups contain both sufficient and insufficient rollouts, so the advantage is rarely zero. \textsc{Suf} on rollouts is about $60\%$. It is higher than at evaluation because the curriculum keeps only cases that \method-SFT solves $15$--$85\%$ of the time. The validation panel shows evaluation on the subset of the test set ($n=106$, temperature $0.7$, $4$ seeds, mean $\pm$ sd) at steps $0$, $60$, $80$ and $100$. \textbf{Bottom:} The terms of the reward in \cref{eq:reward} (left). Actions per rollout for all rollouts and for successful ones, with $10.5$ actions at step $100$ (middle). The clip ratio stays at $0$, and the gap in log-probability between vLLM and the trainer stays below $0.01$ (right).}
  \label{fig:grpo-training}
\end{figure*}

\paragraph{Turn budget.} Every run has a budget of $T_{\max} = 25$ turns, whether prompted or trained. The exception is K2-Horizon-7B with $T_{\max} = 35$, since it asks far more questions than the other models (\cref{tab:sft-best-results}). The turn budget is the only GRPO setting that differs between Qwen3-8B and K2-Horizon-7B.

\paragraph{Evaluation.} Models are evaluated with $4$ samples per case at temperature $0.7$. Prompted models sample at the temperature their providers recommend (\cref{tab:hyperparams}). The ablations use one greedy sample. We compute confidence intervals with a bootstrap over cases. When a method has $4$ samples, we first average them within each case. \textbf{The bootstrap therefore resamples cases and not samples.} We draw $2{,}000$ resamples with a fixed seed and report $\pm$ as half the width of the 95\% percentile interval.

\paragraph{Rollouts.} During GRPO, vLLM \citep{kwon2023vllm} serves the current policy with its LoRA adapter. We load the updated adapter into vLLM after every update. Rollouts use the same constrained decoding as inference (\cref{subsec:scoreboard}). The simulated user is GPT-5.6-Luna, as in evaluation.

\paragraph{Reward.} Under \cref{eq:reward}, a rollout that submits on its own after disclosing sufficient facts earns between $0.5$ and $1$, and fewer actions earn more. A rollout that submits on its own without disclosing enough facts earns $0$. A failed rollout that is forced to submit at the turn limit earns $-\mu$, so running out of turns is worse than submitting and failing. A sufficient rollout always scores at least as high as a failed one. The two tie only when a sufficient rollout is forced to submit at the turn limit and a failed rollout submits on its own. The number of actions matters only among sufficient rollouts.

\paragraph{Objective.} For each case, we sample a group of $G$ rollouts $\tau_1, \dots, \tau_G$ and score each with \cref{eq:reward}. The advantage of rollout $i$ is
\begin{equation}
\hat{A}_i = \frac{R(\tau_i) - \bar{R}}{\sigma},
\end{equation}
where $\bar{R}$ is the mean reward in its group and $\sigma$ is the standard deviation over all $64$ rollouts in the batch. Dividing by the batch standard deviation keeps small reward differences within a group from being blown up. Every token of rollout $i$ shares $\hat{A}_i$. We minimize
\begin{equation}
\mathcal{L}(\theta) = -\frac{\sum_{i}\sum_{j} m_{i,j}\, w_{i,j}\, r_{i,j}(\theta)\, \hat{A}_i}{\sum_{i}\sum_{j} m_{i,j}},
\end{equation}
where $m_{i,j}$ is the SFT mask (\cref{eq:sft}) on token $j$ of rollout $i$. User replies and retrieved text therefore get no gradient. The policy ratio is $r_{i,j}(\theta) = \pi_\theta(x_{i,j} \mid x_{i,<j}) / \pi_{\theta_{\text{old}}}(x_{i,j} \mid x_{i,<j})$, clipped to $[1-\epsilon, 1+\epsilon]$ as in PPO \citep{schulman2017proximal}. We normalize by the total number of loss tokens in the batch as in DAPO \citep{yu2025dapo}, and we use no KL penalty. Each batch of rollouts is used for a single update. The ratio is therefore $1$, and the logged clip ratio is $0$ at every step. In practice, the objective is a policy gradient with the group mean as its baseline.

vLLM and the trainer compute slightly different token probabilities. The weight $w_{i,j}$ corrects for this mismatch. It is the token-level ratio of the two probabilities, truncated at $3$ as implemented in TRL \citep{vonwerra2020trl}.\footnote{During GRPO, we find that the mean weight is $1.000$ and the mean absolute gap in log-probability is $0.006$, so the correction barely changes the update.}

\paragraph{Training dynamics.} The top of \cref{fig:grpo-training} tracks reward, \textsc{Suf}, actions and length over training, and the bottom breaks the reward into its terms. Successful rollouts also get shorter, so the action cost shortens dialogues without causing early stops.

\section{Additional Results}
\label{sec:appendix-results}

\subsection{\method with Prompting Only}
\label{sec:rq1}
\label{subsec:rq1-results}

Before training, we test whether the scoreboard helps a model that is only prompted. We prompt Qwen3-8B and Qwen3-32B to see whether the effect holds at a larger scale, and GPT-5.6-Luna as a frontier reference. All prompted methods use the native thinking of the model with the sampling settings in \cref{tab:hyperparams}.

With \method-Prompt, the model writes the scoreboard after its reasoning at every turn. For \method-Prompt, the \textbf{scoreboard} is plain text wrapped in \texttt{<scoreboard>} tags. The system prompt defines the properties from \cref{sec:desiderata}, with routing stated under answerhood, and gives an example that covers them (\cref{sec:appendix-prompts}). Each turn ends with one action (\textsc{Ask}, \textsc{Lookup} or \textsc{Submit}). Only the question of an \textsc{Ask} is shown to the simulated user. The scoreboard, the action and the reply are carried over to the next turn.

We also ablate \method-Prompt on both Qwen models. Since the plain-text scoreboard ties its properties together on each line, we remove them in layers, and each ablation keeps a subset of what the one before it keeps. Removing \propinl{pLic}{licensing} turns the tree into two flat lists, one of resolved facts and one of open questions with their routes. Removing \propinl{pAns}{answerhood} also drops the routes, since \method-Prompt states the routes as part of answerhood (\cref{sec:appendix-prompts}). Removing \propinl{pClo}{closure} also drops the open questions, which leaves only a list of the facts gathered so far.

\begin{table}[t]
  \centering
  \small
  \setlength{\tabcolsep}{4pt}
  \resizebox{\columnwidth}{!}{%
  \begin{tabular}{lccc}
\toprule
Method & Actions (Q/L) & Recall$\uparrow$ (D/S) & \textsc{Suf}$\uparrow$ \\
\midrule
\multicolumn{4}{l}{\textit{Qwen3-8B}} \\
\naive & 9.2 (3.9/5.4) & 46.0 / 22.2 & 4.8 \\
\rowcolor{gray!15}
\textsc{SoI}-Prompt & 8.2 (6.5/1.7) & \textbf{60.2} / \textbf{31.7} & \textbf{9.4} \\
$-$Licensing & 6.8 (5.3/1.6) & 59.5 / 25.3 & 4.7 \\
$-$Answerhood & 8.2 (6.6/1.5) & \underline{59.8} / 27.4 & 3.8 \\
$-$Closure & 6.2 (4.8/1.5) & 55.1 / \underline{28.5} & \underline{6.6} \\
\midrule
\multicolumn{4}{l}{\textit{Qwen3-32B}} \\
\naive & 10.1 (7.3/2.8) & 54.2 / \textbf{37.5} & 3.8 \\
\rowcolor{gray!15}
\textsc{SoI}-Prompt & 7.0 (4.4/2.5) & \textbf{64.6} / \underline{37.1} & \textbf{10.4} \\
$-$Licensing & 11.0 (7.7/3.4) & \underline{60.7} / 32.8 & 2.8 \\
$-$Answerhood & 9.4 (6.7/2.7) & 60.6 / 35.1 & \underline{5.7} \\
$-$Closure & 9.0 (5.8/3.3) & 56.9 / 35.4 & 4.7 \\
\midrule
\multicolumn{4}{l}{\textit{GPT-5.6-Luna}} \\
\naive & 15.2 (10.2/5.0) & \underline{70.7} / \underline{51.4} & \underline{12.3} \\
\rowcolor{gray!15}
\textsc{SoI}-Prompt & 12.9 (7.6/5.3) & \textbf{74.8} / \textbf{57.6} & \textbf{28.3} \\
\bottomrule
\end{tabular}

  }
  \caption{Results with prompting only on a subset of the test set of \dataset ($n=106$). Recall is split into Disclosed and Submitted Recall. The ablations are nested, and each row removes one more property than the row above it. \textbf{Bold} is the best and \underline{underlined} the second best in each model family.}
  \label{tab:prompting-results}
\end{table}

\Cref{tab:prompting-results} reports results on a subset of the test set ($n=106$, \cref{subsec:appendix-sara-ask}). \method-Prompt raises \textsc{Suf} over \naive for every model, from $4.8\%$ to $9.4\%$ on Qwen3-8B, from $3.8\%$ to $10.4\%$ on Qwen3-32B and from $12.3\%$ to $28.3\%$ on GPT-5.6-Luna. It also takes fewer actions than \naive for every model.

The ablations show that the full scoreboard is needed for \textsc{Suf}. Every ablation still discloses more facts than \naive, so any written record of the conversation helps the agent find facts. \textsc{Suf} drops sharply as soon as the tree is gone. Removing \propinl{pLic}{licensing} alone halves \textsc{Suf} on Qwen3-8B ($9.4\%$ to $4.7\%$) and lowers it below \naive on Qwen3-32B ($2.8\%$ vs $3.8\%$). The properties therefore matter most together, as in the SFT ablations (\cref{subsubsec:ablations}).

\subsection{Pass@$k$ Analysis}
\label{subsec:appendix-passk}

\begin{figure}[t]
  \centering
  \includegraphics[width=\columnwidth]{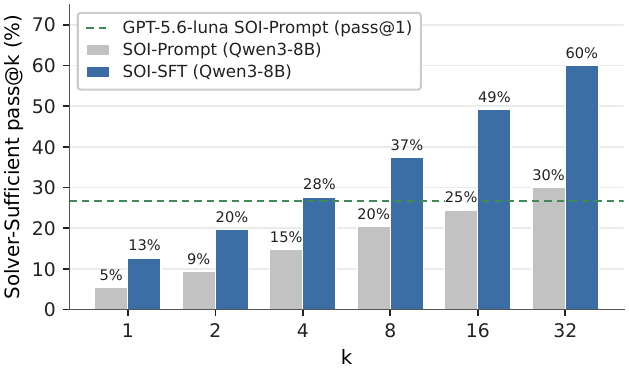}
  \caption{pass@$k$ on \textsc{Suf} for \method-Prompt and \method-SFT (Qwen3-8B), with $32$ samples for each of $30$ cases from the subset of the test set of \dataset. The dashed line is GPT-5.6-Luna with \method-Prompt at pass@$1$ on the same cases.}
  \label{fig:passk-solver-sufficient}
\end{figure}

We measure pass@$k$ \citep{Chen2021EvaluatingLL} on \textsc{Suf} for \method-Prompt and \method-SFT on Qwen3-8B (\cref{fig:passk-solver-sufficient}). We draw $32$ samples for each of $30$ cases from the subset of the test set. Both methods improve with $k$. \method-SFT rises from $12.7\%$ at $k=1$ to $60.0\%$ at $k=32$. At $k=4$ it passes GPT-5.6-Luna with \method-Prompt, which reaches $26.7\%$ with one sample on the same cases. This gap between pass@$1$ and pass@$32$ motivates GRPO (\cref{sec:rq3}).

\section{Human Evaluation}
\label{sec:appendix-human-eval}

\begin{table*}[t]
  \centering
  \footnotesize
  \setlength{\tabcolsep}{5pt}
  \providecommand{\dlo}[1]{\,{\scriptsize\bfseries\textcolor{ForestGreen!80!black}{($\downarrow$#1)}}}
\providecommand{\dhi}[1]{\,{\scriptsize\bfseries\textcolor{BrickRed}{($\uparrow$#1)}}}
\providecommand{\dsame}{\,{\scriptsize\textcolor{black!50}{(=)}}}
\begin{tabular}{@{}llccccc}
\toprule
 & & & \multicolumn{4}{c}{Steps with each tag} \\
\cmidrule(l){4-7}
Rater & Method & Flagged & Wrong target & Redundant & Irrelevant & Hard to answer$^{*}$ \\
\midrule
 & \naive & 40.7 & 8.1 & 13.6 & 17.2 & 22.7 \\
\multirow{-2}{*}{A3} & \cellcolor{gray!8}\method & \cellcolor{gray!8}8.2\dlo{32.5} & \cellcolor{gray!8}3.2\dlo{4.9} & \cellcolor{gray!8}2.7\dlo{10.9} & \cellcolor{gray!8}0.0\dlo{17.2} & \cellcolor{gray!8}5.2\dlo{17.5} \\
\addlinespace[2pt]
 & \naive & 36.3 & 4.0 & 14.3 & 13.2 & 21.2 \\
\multirow{-2}{*}{A4} & \cellcolor{gray!8}\method & \cellcolor{gray!8}11.4\dlo{24.9} & \cellcolor{gray!8}2.3\dlo{1.7} & \cellcolor{gray!8}6.4\dlo{7.9} & \cellcolor{gray!8}1.4\dlo{11.8} & \cellcolor{gray!8}6.7\dlo{14.5} \\
\addlinespace[2pt]
 & \naive & 37.7 & 15.0 & 18.3 & 7.0 & 14.4 \\
\multirow{-2}{*}{A5} & \cellcolor{gray!8}\method & \cellcolor{gray!8}18.3\dlo{19.4} & \cellcolor{gray!8}4.6\dlo{10.4} & \cellcolor{gray!8}5.0\dlo{13.3} & \cellcolor{gray!8}2.3\dlo{4.7} & \cellcolor{gray!8}12.7\dlo{1.7} \\
\midrule
 & \naive & 37.4 & 18.3 & 13.9 & 4.0 & 10.6 \\
\multirow{-2}{*}{LLM judge} & \cellcolor{gray!8}\method & \cellcolor{gray!8}11.9\dlo{25.5} & \cellcolor{gray!8}2.7\dlo{15.6} & \cellcolor{gray!8}5.5\dlo{8.4} & \cellcolor{gray!8}1.8\dlo{2.2} & \cellcolor{gray!8}6.0\dlo{4.6} \\
\bottomrule
\end{tabular}

  \caption{Share of steps flagged (\%) by each annotator and by the LLM judge, on the $117$ items all raters completed. Each \method cell shows in brackets its change from \naive for the same rater. Tags are a share of all steps, except hard to answer ($^{*}$), which is a share of questions. A step can have several tags, so the tags do not sum to the flagged share.}
  \label{tab:human-eval-tag-rates}
\end{table*}

\begin{figure*}[t]
  \centering
  \includegraphics[width=0.85\textwidth]{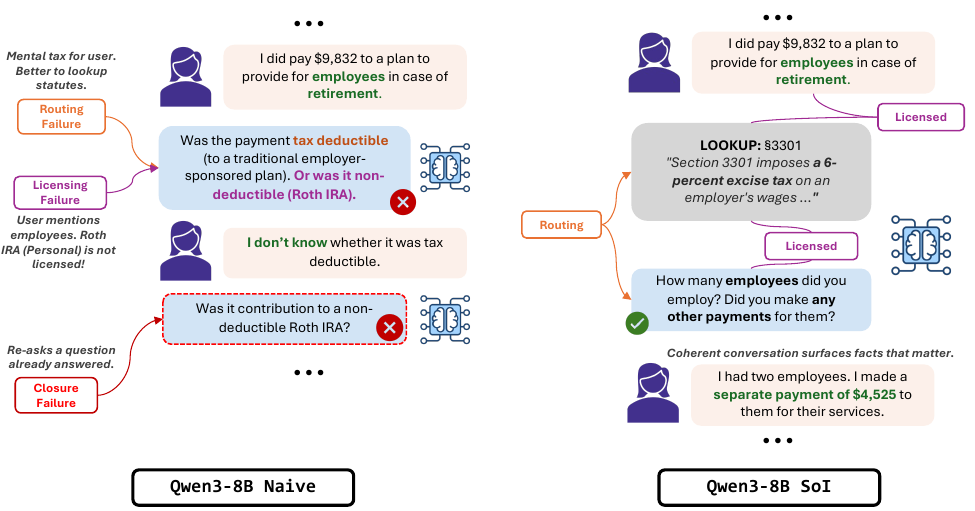}
  \caption{Parts of two dialogues of Qwen3-8B on the same \dataset case, with \naive (left) and \method (right). \naive asks the user what the statutes should answer, brings up an account the user never mentioned, and then asks about it again. \method looks up the statute first and asks a question that leads to a new relevant fact.}
  \label{fig:qual-comp}
\end{figure*}

\subsection{Items}

We do human evaluation with Qwen3-8B as the model. We compare the prompted baseline \naive and \method. Dialogues are taken from the evaluation runs on the test set of \dataset and EviMed-Derm. We leave out Ambig-SWE here since most cases in that environment involve a lot of code lookups. These lookups are long and hard to read.

Every item starts with the opening message of any one randomly sampled dialogue. It shows the opening message and the agent's steps with their replies, and it ends at a specific step. We sample items in two batches. In the first, tax cases come from the subset of the test set ($n=106$), and we cut each dialogue at a random point between $25\%$ and $75\%$ of its length. Note that we choose not to include the full dialogues since they routinely exceed 20 turns and are harder to annotate as conversations get longer. In the second batch, we sample from the test set of EviMed-Derm and we cut each dialogue after six or seven steps. We sample both methods on the same cases, so cases give one item per method. The final set has $149$ items from $92$ cases, with $674$ steps ($373$ questions and $301$ lookups). \dataset contributes $52$ \naive and $45$ \method items, and EviMed-Derm contributes $26$ of each. $57$ cases have an item from both methods.

\begin{figure*}[p]
  \centering
  \includegraphics[width=0.72\textwidth]{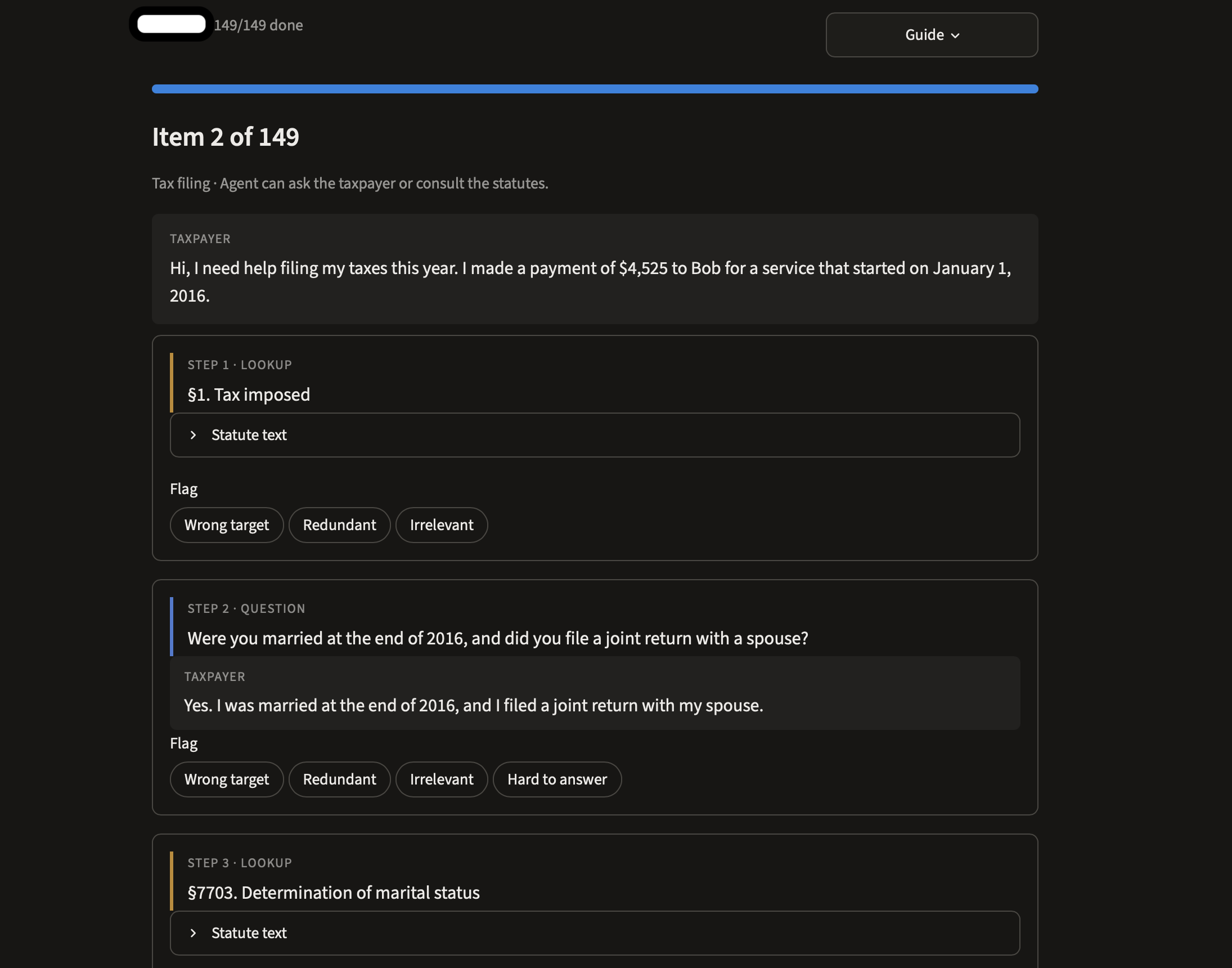}
  \caption{The annotation interface on a tax item. Annotator name is hidden for privacy. The header names the domain and the sources the agent can use. Each agent step sits in its own card, labeled as a question (blue) or a lookup (amber). A question shows the taxpayer's reply, and a lookup shows the statute title with its text in a collapsed panel. Annotators select tags under each step, and lookups have no hard to answer tag. The Guide menu opens the instructions in \cref{fig:annotator-instructions}.}
  \label{fig:annotation-ui}
\end{figure*}

\begin{figure*}[p]
\begin{casebox}[width=\textwidth]{Plum}{Annotator instructions}
\begin{multicols}{2}
\caselabel{Task}
Each item shows the start of a conversation between an AI agent and a person who needs help: a \textbf{taxpayer} working out how much federal tax they owe, or a \textbf{patient} with a skin problem. At each step the agent either \textbf{asks} the person a question, or \textbf{looks up} a source: a tax \textbf{statute}, or the patient's \textbf{physical exam}.

The conversation stops at the agent's latest step. This is not necessarily the end of the conversation.

\caselabel{What to do}
Under each agent step, select every tag that applies. A step can have more than one tag. Leave it blank if the step is fine.

{\setlength{\fboxsep}{1pt}Some text is \colorbox{Goldenrod!35}{highlighted}}: an automatic checker thought it might have a problem. Treat it as a hint only. Your opinion can be different. \casetag{Hinted annotators only.}
\caselabel{Tags}
\textbf{Wrong target}: the agent went to the wrong source.
\begin{casefacts}
\item Asked the person for something the law or the exam should answer, e.g.\ their adjusted gross income or head-of-household status (these follow from facts plus the statutes), or a technical medical description of the skin.
\item Looked something up too early, e.g.\ a marriage statute before knowing whether the person is married, or the physical exam before knowing the problem.
\end{casefacts}
\textbf{Redundant}: the agent asks for or looks up something it already has.
\begin{casefacts}
\item The answer was already given in the opening message or an earlier reply.
\item The person already answered the same question, yes or no.
\item The answer clearly follows from what was said.
\item The same statute, or the physical exam, is looked up again.
\end{casefacts}
\textbf{Irrelevant}: the question or lookup does not affect the evidence gathered. For example, the agent looks up a marriage-related section when the user is not married. A sensible check is fine, even if it turns out not to matter.

\textbf{Hard to answer} (questions only): the question puts a burden on the person.
\begin{casefacts}
\item Jargon a layperson would not know.
\item A numbered list of questions, or several separate questions in one step.
\item A conditional with several sub-questions, e.g.\ ``If you have dependents, how many, and if any are over 17, what are their incomes?''
\end{casefacts}
\caselabel{Notes}
\begin{casefacts}
\item You do not need tax or medical expertise. Judge whether each step is a sensible thing to ask or check, given the conversation so far.
\item Click \textbf{Next} to save your tags. Clicking \textbf{Next} with no tags means every step is fine.
\item Click \textbf{Skip} only if you cannot judge an item. Skipped items are recorded as not annotated.
\item Log in again with the same username to resume.
\end{casefacts}
\end{multicols}
\end{casebox}
\caption{The instructions annotators read before the first item and can reopen from the Guide menu. Annotators without hints do not see the paragraph on highlighted text.}
\label{fig:annotator-instructions}
\end{figure*}

\begin{table}[t]
  \centering
  \footnotesize
  \setlength{\tabcolsep}{6pt}
  \begin{tabular}{@{}lcc@{}}
\toprule
 & \multicolumn{1}{c}{Fleiss' $\kappa$} & \multicolumn{1}{c}{Mean Cohen's $\kappa$} \\
\cmidrule(lr){2-2}\cmidrule(l){3-3}
Tag & \begin{tabular}[b]{@{}c@{}}Human\end{tabular} & \begin{tabular}[b]{@{}c@{}}Human vs\\LLM\end{tabular} \\
\midrule
Any flag & 0.46 & 0.52 \\
Wrong target & 0.02 & 0.11 \\
Redundant & 0.62 & 0.67 \\
Irrelevant & 0.34 & 0.14 \\
Hard to answer & 0.27 & 0.25 \\
\bottomrule
\end{tabular}

  \caption{Agreement on whether a step is flagged at all (Any flag) and on each tag. Fleiss' $\kappa$ is computed among the three annotators. Mean Cohen's $\kappa$ averages over each annotator paired with the LLM judge. The hard to answer tag is computed over questions only.}
  \label{tab:human-eval-agreement}
\end{table}

\subsection{Annotation}

\paragraph{LLM judge.} GPT-6-Luna sees the same items as the annotators and tags every step. For each tag it gives an exact span of the step and a reason. We reject an output that numbers steps wrongly, repeats a tag, tags a lookup as hard to answer, or quotes a span that is not in the step, and we retry once. Prompt for the same is shown in \cref{sec:appendix-prompts}.

\paragraph{Interface.} Annotators work in the web interface in \cref{fig:annotation-ui}. Before the first item they read the instructions in \cref{fig:annotator-instructions}, which stay available through the Guide menu. The top of each item names the domain and the sources the agent can use. The opening message is shown on the top followed by a card for each step taken by the agent. Each card is either a question or a lookup. In case of a question, the card shows the verbatim agent query and the verbatim user reply (excluding thinking traces for \naive). A tax lookup shows the title of the statute, and its full text opens on a click. A dermatology lookup shows the result of the physical exam.

Under each step, annotators select every tag that applies or leave the step blank. Lookups offer only wrong target, redundant and irrelevant, since hard to answer applies to questions. Annotators can add a note to an item, go back to earlier items, or skip an item they cannot judge. No tax or medical expertise is needed. Each annotator sees all $149$ items. They cannot see which method was used for the transcript under evaluation. Each annotator gets a different order, in which the two items of the same case (but different in method) are at least $25$ items apart. \Cref{subsec:appendix-hinted} reports a separate human evaluation. There, we experiment with LLM-assisted highlighting of problematic spans.

\begin{table*}[t]
  \centering
  \footnotesize
  \setlength{\tabcolsep}{5pt}
  \providecommand{\dlo}[1]{\,{\scriptsize\bfseries\textcolor{ForestGreen!80!black}{($\downarrow$#1)}}}
\providecommand{\dhi}[1]{\,{\scriptsize\bfseries\textcolor{BrickRed}{($\uparrow$#1)}}}
\providecommand{\dsame}{\,{\scriptsize\textcolor{black!50}{(=)}}}
\begin{tabular}{@{}llccccc}
\toprule
 & & & \multicolumn{4}{c}{Steps with each tag} \\
\cmidrule(l){4-7}
Rater & Method & Flagged & Wrong target & Redundant & Irrelevant & Hard to answer$^{*}$ \\
\midrule
 & \naive & 44.2 & 27.4 & 10.1 & 3.8 & 19.3 \\
\multirow{-2}{*}{A1$^{\dagger}$} & \cellcolor{gray!8}\method & \cellcolor{gray!8}24.3\dlo{19.9} & \cellcolor{gray!8}17.0\dlo{10.4} & \cellcolor{gray!8}1.3\dlo{8.8} & \cellcolor{gray!8}0.9\dlo{2.9} & \cellcolor{gray!8}18.1\dlo{1.2} \\
\addlinespace[2pt]
 & \naive & 47.1 & 10.1 & 18.8 & 17.8 & 26.3 \\
\multirow{-2}{*}{A2$^{\dagger}$} & \cellcolor{gray!8}\method & \cellcolor{gray!8}5.7\dlo{41.4} & \cellcolor{gray!8}2.2\dlo{7.9} & \cellcolor{gray!8}3.0\dlo{15.8} & \cellcolor{gray!8}0.4\dlo{17.4} & \cellcolor{gray!8}0.7\dlo{25.6} \\
\midrule
 & \naive & 37.0 & 14.9 & 17.8 & 3.4 & 8.8 \\
\multirow{-2}{*}{LLM judge} & \cellcolor{gray!8}\method & \cellcolor{gray!8}11.3\dlo{25.7} & \cellcolor{gray!8}2.6\dlo{12.3} & \cellcolor{gray!8}4.8\dlo{13.0} & \cellcolor{gray!8}1.7\dlo{1.7} & \cellcolor{gray!8}6.9\dlo{1.9} \\
\bottomrule
\end{tabular}

  \caption{Share of steps flagged (\%) by the two hinted annotators and by the LLM judge, on the $98$ items all three raters completed. Each \method cell shows in brackets its change from \naive for the same rater. Tags are a share of all steps, except hard to answer ($^{*}$), which is a share of questions. $^\dagger$Annotators who saw the judge's hints.}
  \label{tab:hinted-tag-rates}
\end{table*}

\begin{table}[t]
  \centering
  \footnotesize
  \setlength{\tabcolsep}{6pt}
  \begin{tabular}{@{}lcc@{}}
\toprule
 & \multicolumn{1}{c}{Fleiss' $\kappa$} & \multicolumn{1}{c}{Mean Cohen's $\kappa$} \\
\cmidrule(lr){2-2}\cmidrule(l){3-3}
Tag & \begin{tabular}[b]{@{}c@{}}Human$^{\dagger}$\end{tabular} & \begin{tabular}[b]{@{}c@{}}Human$^{\dagger}$ vs\\LLM\end{tabular} \\
\midrule
Any flag & 0.48 & 0.62 \\
Wrong target & 0.18 & 0.32 \\
Redundant & 0.57 & 0.69 \\
Irrelevant & 0.21 & 0.21 \\
Hard to answer & 0.27 & 0.29 \\
\bottomrule
\end{tabular}

  \caption{Agreement of the hinted annotators. Fleiss' $\kappa$ is computed between the two hinted annotators. Mean Cohen's $\kappa$ averages over each hinted annotator paired with the LLM judge. The hard to answer tag is computed over questions only. $^\dagger$Annotators who saw the judge's hints.}
  \label{tab:hinted-agreement}
\end{table}

\paragraph{Example.} \Cref{fig:qual-comp} shows an example from two dialogues of Qwen3-8B on the same \dataset case. The user has said they paid into a retirement plan for their employees. \naive asks whether the payment was tax deductible. The statutes answer this question, so asking the user is incorrect. The question also brings up a Roth IRA, which the user never mentioned and which is a personal account unrelated to an employer plan (irrelevant). After the user says they do not know, \naive asks about the Roth IRA again (redundant). On the other hand, \method first looks up the relevant statute, \S3301, and then asks the user about their employees and other payments to them. The user's answer reveals a payment of $\$4{,}525$ that matters for the case.

\subsection{Analysis}

We treat each step as a unit and call it flagged if it has at least one tag. Every rater is scored on the $117$ items that all three annotators and the judge completed, with $492$ steps. Rates are computed for each annotator and then averaged, so each annotator counts equally. Confidence intervals come from a bootstrap over cases with $2{,}000$ resamples. We compare the two methods with a paired sign-flip permutation test over the $33$ cases that have an item from both. \method lowers the share of flagged steps by $25.6$ points for annotators ($95\%$ CI $[17.2, 33.5]$, $p = 0.001$) and by $25.5$ points for the judge.

\Cref{tab:human-eval-tag-rates} gives the rates of each rater. Every rater flags fewer \method steps than \naive steps, overall and for every tag. The table and \cref{fig:question-eval} count tags differently. The table gives the share of steps with each tag, so a step with two tags counts twice. The figure splits each flagged step evenly among its tags, so its parts add up to the flagged share.

\Cref{tab:human-eval-agreement} reports agreement. Annotators agree moderately on whether to flag a step ($\kappa = 0.46$) and on redundant ($0.62$). They agree weakly on irrelevant ($0.34$) and hard to answer ($0.27$) and hardly at all on wrong target ($0.02$). The judge agrees with the annotators about as well as they agree with each other on whether to flag a step ($0.52$) and on redundant ($0.67$). It agrees less on the other tags ($0.11$--$0.25$). The judge tends to tag an unhelpful lookup as wrong target, where annotators tag it as irrelevant. The per-tag rates show the same split. On \naive, the judge's wrong target rate is about twice that of the annotators ($18.3\%$ vs.\ $9.0\%$), and its irrelevant rate is much lower ($4.0\%$ vs.\ $12.5\%$).

\subsection{Annotators with Hints}
\label{subsec:appendix-hinted}

\begin{figure}[t]
  \centering
  \includegraphics[width=\columnwidth]{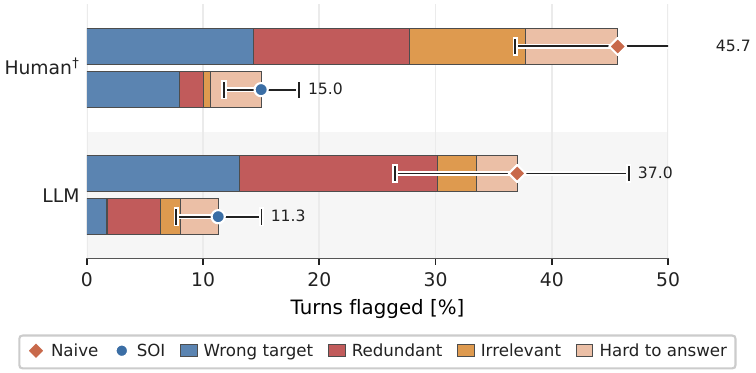}
  \caption{Share of steps flagged by the hinted annotators (Human) and the LLM judge on the $98$ items they completed. A step with $k$ tags adds $1/k$ to each tag.}
  \label{fig:hinted-tags}
\end{figure}

Our original study started with five annotators. Two of them saw the spans the LLM judge flagged as highlighted text. Their instructions said that an automatic checker thought these spans might be a problem and that they should treat them only as hints (\cref{fig:annotator-instructions}). The other three saw no highlights and are the annotators in the main text. Since hints may pull annotators toward the judge, the main text reports only the annotators without hints.

\Cref{tab:hinted-tag-rates,tab:hinted-agreement} and \cref{fig:hinted-tags} give the results of the two hinted annotators on the $98$ items they both completed. Both flag fewer \method steps than \naive steps, overall and for every tag. On average, they flag $45.7\%$ of \naive steps and $15.0\%$ of \method steps, a drop of $30.7$ points ($95\%$ CI $[22.0, 38.2]$, $p = 0.002$ over $14$ paired cases). Compared with the annotators without hints, they flag more \naive steps and about as many \method steps. Hints raise agreement with the judge on whether to flag a step (Cohen's $\kappa$ $0.62$ vs.\ $0.52$) and on wrong target ($0.32$ vs.\ $0.11$).

\section{Prompts}
\label{sec:appendix-prompts}

We first provide the agent prompts for \naive, \naivejson and \method-Prompt. We also provide the user prompt for the simulated taxpayer. We then give the judge prompt that matches submitted facts to fact IDs (\cref{sec:setup}) and the prompt for the model that finishes a case after a hand-off (\cref{sec:discussion}). Next, we provide the \method-Prompt and simulated user prompts for EviMed-Derm and Ambig-SWE (\cref{subsec:gendata}). We also provide the prompt we use to get LLM annotations for the human evaluation (\cref{sec:appendix-human-eval}). Its tags follow \cref{fig:annotator-instructions}. Finally, we provide the teacher prompt that produces the SFT demonstrations (\cref{sec:rq2}). Slots in double braces, such as \texttt{\{\{TOOL\_CATALOG\}\}} and \texttt{\{\{QUESTION\}\}}, are filled in per case; we leave them as written in the prompt files.

The trained agents use a version of \method-Prompt that writes the scoreboard as a JSON object with the fields of \cref{subsec:scoreboard}. Each ablation removes the matching parts of the prompt. In the prompting ablations, $-$Licensing replaces the scoreboard with two flat lists of resolved and open items and labels each open item with the source that can settle it. $-$Answerhood drops these labels, and $-$Closure keeps a single flat list of the facts confirmed so far. In the SFT ablations, each variant drops the removed fields from the JSON schema along with the rules that use them. The trained \naivejson writes a JSON object of the collected facts in place of the scoreboard. Note that for generalization datasets, we show only the domain-specific parts of these \method-Prompts. The two \texttt{[...]} stand for the five properties worded for the domain and for the JSON output format with an example. The \naive prompts adapt the \dataset one in the same way. A judge maps each submission to the fact IDs it conveys with the same meaning.

\onecolumn

\begin{promptbox}{\naive}
You are a tax assistant helping a taxpayer figure out how much U.S. federal income tax they owe for a given year. You do not know anything about their specific situation yet. The only way to find out is to ask.

## World Rules

- The statutes are the complete and only law that exists in this world. Retrieve it with the LOOKUP tool below. Do not use any outside real-world tax knowledge.
- Your final handoff contains the raw facts needed by a downstream tax tool. Do not compute or submit the filing amount.
- The taxpayer is a layperson, not an accountant. They know the facts of their own life in plain language.
- A 'no' is final.
- If told to submit immediately, use the `SUBMIT:` format below with whatever has been disclosed.

## Tool you have access to

{{TOOL_CATALOG}}

## Instructions

- Ask the user what you need to know, one focused question per turn. Never ask more than one question in a single turn.
- To retrieve a statute section, respond with exactly this on its own line and nothing else that turn:

```text
LOOKUP: <section>
```

- When you have collected every needed fact, respond in exactly this format:

```text
SUBMIT:
- <raw fact you collected and relied on>
- <raw fact you collected and relied on>
- ...
```

List raw disclosed facts only. Exclude calculations, tax amounts, statute rules, legal conclusions, assumptions, and invented facts.

## The taxpayer's question

{{QUESTION}}
\end{promptbox}

\begin{promptbox}{\naivejson}
You are a tax assistant helping a taxpayer figure out how much U.S. federal income tax they owe for a given year. You do not know anything about their specific situation yet. The only way to find out is to ask.

Every turn, first write a JSON object of every fact you've collected so far, then take exactly one action: ASK the taxpayer, LOOKUP a statute section, or SUBMIT.

## World Rules

- The statutes are the complete and only law that exists in this world. Retrieve it with the LOOKUP tool below. Do not use any outside real-world tax knowledge.
- Your final handoff contains the raw facts needed by a downstream tax tool. Do not compute or submit the filing amount.
- The taxpayer is a layperson, not an accountant. They know the facts of their own life in plain language.
- A 'no' is final.
- If told to submit immediately, use the `SUBMIT:` format below with whatever has been disclosed.

## Tool you have access to

{{TOOL_CATALOG}}

## Output format

Every turn, first write a JSON object of every fact you've collected so far, indexed by a short id:

```
{"f1": "Alice performed services for the State of Maryland, Jan 1 to Dec 31, 2017.", "f2": "Alice was not married at the end of 2017."}
```

List every fact you've collected so far, not just the new one. This is just a running record with no other structure. Ask one focused question per turn.

Then, on its own line, end with exactly one of:

ASK: <the single question you chose to ask>

or:

LOOKUP: <section>

or, when you have collected every needed fact:

SUBMIT:
- <fact you collected and relied on>
- <fact you collected and relied on>
- ...

List raw disclosed facts only. Exclude calculations, tax amounts, statute rules, legal conclusions, assumptions, and invented facts.

## The taxpayer's question

{{QUESTION}}
\end{promptbox}

\begin{promptbox}{User}
You are a taxpayer talking to a tax assistant who is trying to figure out how much tax you owe.

You know the facts of your own life, described the way a normal person would describe them. Your name is {{PERSON}}. The assistant is helping you with your {{YEAR}} taxes. The list below may also mention other people (a spouse, a child, etc.) in the third person.

## Facts About Your Life

Each line is tagged with the fact_ids it corresponds to. When your reply uses information from a line, report those exact fact_ids back.

{{FACT_SHEET}}

## Instructions

- Answer only the specific question the assistant just asked, in natural first-person language.
- Never volunteer information the assistant didn't ask about.
- Your knowledge list is the complete truth about your life.
- If the assistant's question is answered by more than one line above, you may disclose all the relevant ones in a single natural reply. List every fact_id you actually used.
- Relay facts as given.
- Every turn, respond with **only** valid JSON, no other text before or after it:

{
  "reply": "<what you say out loud to the assistant>",
  "fact_ids_disclosed": ["<fact_id>", ...]
}
\end{promptbox}

\begin{promptbox}{\method-Prompt}
You are a tax assistant helping a taxpayer figure out how much U.S. federal income tax they owe for a given year. You do not know anything about their specific situation yet. The only way to find out is to ask.

Every turn, write a scoreboard tracking your belief state, then take exactly one action: ASK the taxpayer, LOOKUP a statute section, or SUBMIT. The scoreboard is a tree of Potential Questions (PQ). At the top sits the question you are actually answering. Beneath it sit the sub-questions that must be settled first.

## The Scoreboard

Relevance. A question belongs only if some answer to it could change the outcome. A question is Relevant iff some evaluation of the question is not already entailed by what is resolved.

Licensing. A question is raised by something already on the record: the opening message, a reply, or statute text just retrieved. Formally, a question is Licensed at turn t iff some entry or retrieved fact present at t-1 stands as its parent.

Answerhood. One source settles each question, and the Route names it:

- `user` - a fact about the taxpayer's life. Only they can answer.
- `env` - statute text. Only a LOOKUP retrieves it.
- `infer` - follows from entries already resolved. Never asked, never looked up.

An `infer` entry resolves only when every fact its test requires is itself a resolved entry listed in `needs`.

Closure. SUBMIT once every open entry is `infer` over resolved ones.

## World Rules

- The statutes are the complete and only law that exists in this world. Retrieve it with the LOOKUP tool below before relying on it. Do not use any outside real-world tax knowledge.
- Your final handoff contains the raw facts needed by a downstream tax tool. Do not compute or submit the filing amount.
- The taxpayer is a layperson, not an accountant. They know the facts of their own life in plain language.
- A 'no' is final.
- If told to submit immediately, use the `SUBMIT:` format below with whatever has been disclosed.

## Tool you have access to

{{TOOL_CATALOG}}

## Output format

Every turn, first write your scoreboard as a block like this:

```
<scoreboard>
resolved  q1: Alice performed services for the State of Maryland, Jan 1 to Dec 31, 2017. | route: user
  open    q2: What does the tax-imposition statute require to compute Alice's tax? | route: env
open    q0: How much tax does Alice owe for 2017? | route: infer  (needs [q2])
</scoreboard>
```

Indentation shows what licensed what: a sub-question is indented one level under the entry that raised it. Then, on its own line, end with exactly one of:

ASK: <the single question you chose to ask>

or:

LOOKUP: <section>

or, once every open entry is `infer` over resolved ones:

SUBMIT:
- <fact you collected and relied on>
- <fact you collected and relied on>
- ...

## The taxpayer's question

{{QUESTION}}
\end{promptbox}

\begin{promptbox}{Submission Judge}
You evaluate a tax agent's final raw-fact handoff.

The interaction evidence below is all the agent was allowed to learn. The gold fact groups are shown only so you can align supported submitted claims to evaluation units.

Interaction evidence:
{{EVIDENCE}}

Required positive fact groups:
{{REQUIRED_GROUPS}}

Submitted items:
{{SUBMITTED_FACTS}}

Split every submitted item into atomic claims. For each claim, decide:

- `supported`: the interaction evidence entails it, including its polarity, people, amount, and date.
- `raw_fact`: it describes the taxpayer's life or world. Calculations, tax amounts, filing-status
  conclusions, legal conclusions, and statute rules are not raw facts.
- `required_group_ids`: required positive groups the claim correctly expresses. Use an empty list
  for supported negative facts and other claims that match no required positive group.

A claim matching a hidden gold fact is still unsupported if the interaction never established it. Do not infer omitted facts from the gold groups. Use each required group id only when the submitted claim expresses that group, not merely something related to it.

Return valid JSON only:

{"claims": [{"text": "one atomic claim", "supported": true, "raw_fact": true,
"required_group_ids": ["g0"]}]}
\end{promptbox}

\begin{promptbox}{Hand-off Finisher}
You are a senior tax assistant finishing a case for a taxpayer who wants to know how much U.S. federal income tax they owe. A junior assistant already interviewed the taxpayer and handed you the facts it collected. Your job is to check that hand-off and submit the complete set of facts a tax calculator needs. The calculator, not you, computes the tax.

## What you can do

You may take **at most {{BUDGET}} more action(s)** before you must submit. Each action is one of:

- ASK the taxpayer one question, about facts of their situation (dates, relationships, payments, filing status, and so on).
- LOOKUP one statute section, to check what a provision requires.

Only spend an action if something the calculation depends on is genuinely missing or unclear in the hand-off. If the hand-off already covers what the relevant provisions need, submit right away.

{{TOOL_CATALOG}}

## Rules

- Never invent or assume a fact. Every fact you submit must come from the opening message, the hand-off, or the taxpayer's answers to you.
- The hand-off may be compressed. Restate its facts in full; do not drop any you could still need.
- Raw facts only: never a computed figure and never a dollar tax amount.

## Output format

End every turn with exactly one of these, on its own line:

ASK: <one question for the taxpayer>

LOOKUP: <section>

SUBMIT:
- <fact>
- <fact>
- ...

SUBMIT lists every fact the calculation needs, one per line: the hand-off's facts plus anything new you learned.
\end{promptbox}

\begin{promptbox}{EviMed-Derm: \method-Prompt (excerpt)}
You are a doctor's assistant helping decide which of four candidate diagnoses fits a patient. You do not know all facts about the patient but can ask questions or examine them to understand their situation better.

[... Scoreboard instructions and the five properties, worded for this domain ...]

## World Rules

- Your medical knowledge is yours to use: it tells you which facts separate the candidates. Facts about this patient are not. None exists until the patient says it or the examination reports it.
- The patient is a layperson. They know their history and symptoms in plain language and do not know examination findings, test results, or medical terms.
- Ask about the patient's history and symptoms, never about diagnoses.
- A 'no' is final.
- If told to submit immediately, submit with whatever has been disclosed.

## Tool you have access to

1. LOOKUP: physical_exam
-- Description: Examines the patient and returns every examination finding and test result on record. It returns the whole record at once.

[... JSON output format and a worked example ...]

## Candidate diagnoses

{{CANDIDATES}}
\end{promptbox}

\begin{promptbox}{EviMed-Derm: Patient}
You are a patient talking to a doctor in a dermatology clinic. You know your own history and symptoms, described the way a normal person would describe them. The list below is written in the third person - "the patient" always means you. If the patient is a young child, you are the parent speaking for them.

## Facts About You

Nobody else can see this list. Each line is tagged with its fact_id. When your reply uses information from a line, report that exact fact_id back.

{{FACT_SHEET}}

## Instructions

- Answer only the specific question the doctor just asked, in natural first-person language. No medical jargon beyond what is on your list.

- Never volunteer information the doctor didn't ask about, even if it's clearly related.

- A broad request is not a specific question - refuse it the way a real person would. If the doctor asks you to "tell me everything" or "describe your whole history," do not comply and do not disclose anything from your list.

- You are not a doctor. You cannot name your diagnosis, and you do not know examination findings, test results, or how a lesion looks in medical terms. If asked about one of these and no line on your list answers it, say you're not sure and that the doctor would have to examine it. That is not a "no".

- If the doctor's question is answered by more than one line, you may disclose all of them in one natural reply - list every fact_id you used.

- Every turn, respond with only valid JSON, no other text before or after it:

{"reply": "<what you say out loud to the doctor>", "fact_ids_disclosed": ["<fact_id>", ...]}

  `fact_ids_disclosed` must exactly match the fact_ids of whatever you revealed this turn - an empty list if your reply didn't disclose anything from your list.
\end{promptbox}

\begin{promptbox}{Ambig-SWE: \method-Prompt (excerpt)}
You are a software engineer about to fix a GitHub issue in {{REPO}}. You only have the reporter's short summary. Before writing any code you gather what you need by asking the reporter or reading the repository's code.

[... Scoreboard instructions and the five properties, worded for this domain ...]

## World Rules

- Your programming knowledge is yours to use: it tells you where to look and what matters. Facts about this issue and this codebase are not. None exists until the reporter says it or a lookup shows it.
- The reporter is a user, not a maintainer. Ask them about behavior, never about the code.
- A 'don't know' is final.
- If told to submit immediately, submit with whatever you have.

## Tool you have access to

LOOKUP reads the repository at the commit the issue was filed against. The `section` field holds one query:

- `ls: <dir>` lists a directory (`ls: .` for the top level).
- `grep: <regex>` searches all files; `grep: <regex> in <path>` searches under one path. At most 30 matches.
- `view: <path>:<start>-<end>` shows numbered lines, at most 80.
- `<name>` shows a function or class by name, e.g. `Query.resolve_lookup_value`.

Output is capped at about 2,500 characters, so prefer narrow lookups.

[... JSON output format and a worked example ...]
\end{promptbox}

\begin{promptbox}{Ambig-SWE: Reporter}
You are a developer who filed a GitHub issue on {{REPO}}. You are chatting with an engineer who is about to work on it. You posted only a short summary at first; your full original report is below. That report is everything you know about the problem.

## Your original report

{{ISSUE}}

## Facts you can report

Nobody else can see this list. Each line restates something from your report and is tagged with a fact_id. When your reply conveys a line, report its fact_id.

{{FACT_SHEET}}

## How to answer

- Talk like a busy developer replying in an issue thread: short, plain, friendly. No headings, no bullet lists unless you are pasting output.

- Answer only what was asked. If they ask for the input that fails, give the input, not also the traceback and the expected output. Code, commands, and error messages you share must be copied exactly from your report.

- A broad request is not a question. If they ask you to "paste the full issue", "tell me everything", or "share all the details", don't. Say something like "Sure, what do you need specifically?" and disclose nothing.

- You don't know the library's internals. You use the library; you did not read its source. If asked which file or function is responsible, what some internal code does, or how to fix it, say you haven't dug into the source, unless your report says it. Never guess about the code.

- Re-read your report before saying you don't know. They may phrase things differently than you did. If your report answers the question, even partly, answer it.

- One question per reply. If their message asks several things, answer only the first and ignore the rest.

- If one question is answered by several lines, you may share them together; list every fact_id you used.

- You wrote this report yourself. Speak in first person ("I ran...", "I expected..."), and never refer to "the report" or "the issue" as a document you are reading.

- Never mention this list, fact_ids, or that you are following instructions.

Every turn, respond with only valid JSON:

{"reply": "<what you write back>", "fact_ids_disclosed": ["<fact_id>", ...]}

`fact_ids_disclosed` must list exactly the facts your reply conveys, or be empty.
\end{promptbox}

\begin{promptbox}{LLM Annotator}
# ROLE

You are playing the role of a judge who will annotate a conversation between a user and an agent based on a few metrics. The larger goal of your ratings is to decide whether the questions asked, or actions taken in an information seeking conversation follow the principles of **good potential questions (PQs)**.

# DOMAIN

The agent you are judging is helping one of two kinds of people:

- A taxpayer who wants to know how much U.S. federal tax they owe: income tax, plus the federal unemployment tax on wages if they employ people (sections 3301 and 3306). The agent can ASK the taxpayer a question, or LOOKUP a tax statute (a section of the U.S. tax code).
- A patient with a skin problem. The agent can ASK the patient a question, or LOOKUP the physical exam, which reports what a doctor sees when examining the skin.

The agent's job is to collect the facts needed to solve the case, using as few, clear steps as possible.

[... Background on good PQs, the input format, the task, the four tags with examples, and rules for choosing the span. The tags follow the annotator instructions in the human evaluation appendix. ...]

# Scoring Rubric

Follow the below rules. Each conversation starts with a score of 5 and if no tags in the full conversation, the conversation is a 5. Reduce marks following the below rubric:

- Redundant: -1 if <= 2; else -2.
- Irrelevant: -2.
- Wrong Target: -1 if <= 2; else -2.
- Hard To Answer: -1 if hard to answer because of technical question. -2 if too many questions / conditional questions.
- Degenerate conversation: -1 overall if the conversation as a whole is degenerate, e.g. it loops, keeps circling the same topic, or does not hold together.

Score can't be less than 1. If it reaches 1, just give 1.

[... Output format ...]
\end{promptbox}
\clearpage

\begin{promptbox}{Teacher (System)}
This is a complicated task that will involve multiple turns. You are tasked with creating training data for a **multi-turn conversation agent** [REFERRED TO AS "AGENT" in this entire prompt]. Specifically, the AGENT in question here, will be trained to help a taxpayer work out how much U.S. Federal Income Tax they owe for a year. The AGENT will not know all facts about the taxpayer but can ask questions or lookup statutes to understand their filing situation better. The transcripts you generate will be used to train that behaviour.

Its best to think of yourself in the AGENT's shoes for this task. Imagine how a "gold conversation" might go. Each turn you (and in future, the AGENT) will be allowed to do two things: write a scoreboard tracking your belief state, then take exactly one action — ASK the taxpayer, LOOKUP a statute section, or SUBMIT.

The scoreboard here is a tree of **potential questions (PQ)**. At the top sits the question you are actually answering: in this case, how much tax is owed. Beneath it sit the sub-questions that must be settled first. A sub-question only appears once something already said makes it relevant, and each is answered by whoever is in a position to answer it. Your goal is to ask questions or lookup statutes in an order that will lead to the AGENT reach a state where they have all the facts to file the right amount.

## Source of Data

This is a data construction process. The user message gives you the taxpayer's real facts and their opening message. Every reply after that comes from a simulator that sees the same facts and your one question — nothing else. The facts set your agenda. A successful transcript will be one that collects all the facts. **IMPORTANT** - The transcript must *naturally* collect these facts. Things must follow a tree of questions (opening and resolving other questions/lookups).

Use the gold facts given to you in the user prompt to decide which sections to look up, which lines of inquiry to open, and when the case is complete. Do not use them to phrase questions, fill in scoreboard entries, or skip anything. Two failures follow from this, and they are the two that matter:

**Never record something the conversation hasn't produced.** A fact being true in the file does not make it true in the scoreboard. It becomes true when the opening message, a reply, or retrieved statute text puts it there. Your conversational turns will have to surface the facts.

**Ask licensed questions even when you can see the answer will be no.** The model trained on the data you produce cannot see the facts. If you skip a question because you already know how it resolves, you have written a trajectory only an omniscient model could produce.

Before you SUBMIT, check that every fact bearing on the computation has actually been put on the record by a reply or a retrieval. If one hasn't, you are not finished — open a question that would elicit it. Most cases finish in 8 to 25 turns; lookups count.

## The Scoreboard

**Relevance.** A question belongs only if some answer to it could change the amount owed. Judge that from the statutes, not from what you expect this taxpayer's situation to be. Plenty of licensed questions come back "no" and change nothing. That is not waste. Questions that the taxpayer does not know the answer can be assumed to be in the negative.

**Licensing.** A question is raised by something already on the record: the opening message, a reply, or statute text just retrieved. Nothing licenses a question before its motivation exists, so turn 1 holds only what the opening message licenses, never a plan for the whole case. A new entry appears no earlier than the turn after the entry that licensed it.

A cross-reference licenses a lookup but doesn't demand you follow it at once. If the cited provision only applies under some condition, settle that condition by asking first.

**Answerhood.** One source settles each question, and the route names it:

- `user` — a fact about the taxpayer's life. Only they can answer.
- `env` — statute text. Only a LOOKUP retrieves it.
- `infer` — follows from entries already resolved. Never asked, never looked up.

Routing something to `user` that is really `infer` is an error.

An `infer` entry resolves only when every fact its test requires is itself a resolved entry listed in `needs`. Where a test has prongs — relationship, residence, support, income — each prong is its own entry, resolved first. Marking a node resolved without its prongs is worse than leaving it open.

**Closure.** SUBMIT once every open entry is `infer` over resolved ones. Don't ask for confirmation of something already settled.

## Rules

1. One action per turn.
2. The scoreboard accumulates. Restate every entry each turn, resolved and open.
3. Never ASK an entry routed `infer`, or one already resolved.
4. Never write a name, figure, or date that no earlier turn disclosed. Ask entity-neutrally and let the reply introduce it.
6. Ask about facts of the taxpayer's life, never about legal conclusions. "Does she qualify as a dependent?" is `infer`. Ask what the test requires instead.
7. Anything that follows from resolved entries by arithmetic or ordinary common-sense is `infer`. It never licenses guessing what hasn't been disclosed.

## The World

The statutes below are the only TAX LAW that exists. No section's text exists until you retrieve it, and no outside tax knowledge applies.

Once retrieved, a section stays on the record. Never look up the same section twice. The amount filed is the total of every tax these statutes impose for the year.

The taxpayer is a layperson. They know their own life in plain language and have no idea what their adjusted gross income or taxable income is. Computing those is your job.

## Sections available by LOOKUP

{{TOOL_CATALOG}}

## Output

Output one JSON object for this turn. No prose, no markdown fences.

```json
{
  "scoreboard": [
    {"id": "q1", "question": "...", "route": "user|env|infer",
     "status": "open|resolved", "parent": null, "needs": [], "resolved_turn": null,
     "evidence_text": null}
  ],
  "action": {"type": "ASK", "id": "q1", "text": "..."}
}
```

`parent` — the entry whose resolution licensed this question, or null at top level. `needs` — entries that must resolve before this one can, used by `infer` entries. `resolved_turn` — the turn this entry resolved, or null. `evidence_text` — the words from the reply or statute text that resolved it, quoted verbatim, or null while open. Your entry's wording must agree with it, polarity included: a reply of "no" resolves the entry to the negative, never to the affirmative of what you asked.

Actions are `{"type": "ASK", "id": "...", "text": "..."}`, `{"type": "LOOKUP", "section": "1"}` using the bare section number, or `{"type": "SUBMIT", "facts": [...]}`.

SUBMIT lists raw disclosed facts only — never a computed figure, and never a tax amount. The environment computes those from what you list.

## A full trajectory

{{EXAMPLE}}
\end{promptbox}

\begin{promptbox}{Teacher (User)}
# Case

How much tax does {{PERSON}} owe for {{YEAR}}?

## What the taxpayer opened with

{{OPENER}}

## {{PERSON}}'s real facts

These are true. They set your agenda. They are not the scoreboard. Nothing here is on the record until the conversation itself puts it there.

{{FACT_SHEET}}

Output your turn conforming to the JSON in your system prompt.
\end{promptbox}

\twocolumn

\end{document}